\pdfoutput=1
\documentclass{article} %
\usepackage{iclr2027_conference,times}
\usepackage{iftex}
\ifXeTeX
  \usepackage{fontspec}
\fi

\usepackage{amsmath,amsfonts,bm}

\def\eqref#1{equation~\ref{#1}}

\def\1{\bm{1}}

\DeclareMathAlphabet{\mathsfit}{\encodingdefault}{\sfdefault}{m}{sl}
\SetMathAlphabet{\mathsfit}{bold}{\encodingdefault}{\sfdefault}{bx}{n}

\newcommand{\dsTokens}{1.1--1.5}
\newcommand{\lrAll}{2.6--6.5}
\newcommand{\freqRange}{$-3.5$ to $+0.7$}
\newcommand{\isoRange}{0.3--2.6}
\newcommand{\isoShare}{10--46}

\newcommand{\discRange}{0.7--2.5}
\newcommand{\discShare}{24--53}
\newcommand{\discCoordRange}{0.4--2.5}
\newcommand{\discTrain}{0.8--2.5}
\newcommand{\discTransfer}{0.3}
\newcommand{\sevenDisc}{0.7--1.6}
\newcommand{\gapClosed}{9--24}
\newcommand{\ciHalf}{0.2--0.8}
\newcommand{\oracleCut}{12--24}
\newcommand{\catMin}{+0.8}
\newcommand{\catMinName}{translation}
\newcommand{\catMax}{+7.1}
\newcommand{\catMaxName}{summarization}

\newcommand{\eceLR}{0.005--0.007}
\newcommand{\eceLRdepth}{0.033}
\newcommand{\eceIso}{0.024--0.029}
\newcommand{\eceFreq}{0.17--0.18}

\newcommand{\accDepthOne}{10--14}
\newcommand{\accDepthFour}{57--79}
\newcommand{\qOneTrieOne}{36--61}
\newcommand{\qOneTrieThree}{67--88}

\newcommand{\qOneDsOne}{24--31}
\newcommand{\qOneDsThree}{36--41}
\newcommand{\qOneShare}{45--65}

\newcommand{\scaleEffect}{0.9--4.6}
\newcommand{\evidenceEffect}{1.0--2.2}
\newcommand{\sevenRetrOnly}{0.9--1.7}
\newcommand{\sevenFull}{2.9--3.8}
\newcommand{\transferDelta}{$-0.2$ to $+0.2$}
\newcommand{\tempDiff}{$-1.3$ to $+0.1$}
\newcommand{\dpowDiff}{$-0.7$ to $+0.1$}
\newcommand{\sibGain}{$-0.7$ to $+1.4$}
\newcommand{\sibLoss}{1.5--4.6}
\newcommand{\sibLossAll}{1.3--5.0}
\newcommand{\groupLossMax}{0.62}
\newcommand{\compOracleOwn}{19.3--27.5}

\newcommand{\compOracleTrh}{40.8--48.2}
\newcommand{\compWorstNative}{15.1}
\newcommand{\compWorstIso}{3.7}
\newcommand{\compLRBest}{4.7}

\newcommand{\gbOverLR}{0.4--1.3}
\newcommand{\gbOwnEight}{5.0}
\newcommand{\gbAllEight}{6.2}
\newcommand{\llamaCompLoss}{4.8--6.0}
\newcommand{\llamaCompLROwn}{3.4--4.1}
\newcommand{\llamaCompLR}{4.4--5.7}
\newcommand{\llamaCompGB}{6.6--8.3}
\newcommand{\lenMaxDepth}{7}
\newcommand{\lenFirst}{1.5--2.5}

\newcommand{\lenTopRatio}{2.8--3.5}
\newcommand{\lenMid}{0.4}
\newcommand{\lenIsoTop}{58--87}
\newcommand{\lenIsoFirst}{47}
\newcommand{\lenSevenFirst}{1.9}
\newcommand{\lenSevenTop}{1.6}
\newcommand{\lenRetrFirst}{0.3}
\newcommand{\lenRetrTop}{1.4}
\newcommand{\lenNoSamTop}{1.4}
\newcommand{\cppMaxDelta}{$5\times10^{-15}$}
\newcommand{\cppRounds}{13159}
\newcommand{\cppRetrievalEqual}{217400/217400}
\newcommand{\dsEnoughGen}{16}
\newcommand{\dsEnoughLabels}{0.11}
\newcommand{\dsTol}{0.1}

\newcommand{\dsFullGen}{512}
\newcommand{\sOneLR}{2.6--3.8}
\newcommand{\sTwoLR}{2.6--3.8}
\newcommand{\sOneIsoDrop}{0.5}
\newcommand{\sOneMaxDiff}{0.1}
\newcommand{\sOneEce}{0.036}

\newcommand{\cppGBDiff}{0.08}
\newcommand{\cppTauLR}{0.07}
\newcommand{\cppTauNative}{0.4}
\newcommand{\sbCopy}{5--24}
\newcommand{\heLR}{1.9--5.7}

\newcommand{\heFreq}{$-2.9$ to $-0.4$}
\newcommand{\heFreqWorst}{2.9}

\newcommand{\heTau}{2.12--2.26}
\newcommand{\heOverlap}{18}
\newcommand{\heCopy}{14--26}
\newcommand{\ceLR}{4.5--24.5}

\newcommand{\ceIso}{$-2.7$ to $+11.0$}
\newcommand{\ceFreq}{$+0.3$ to $+14.6$}

\newcommand{\ceTau}{3.09--4.66}
\newcommand{\ceOverlap}{12}
\newcommand{\ceCopy}{56--85}

\newcommand{\engLRvsSSSD}{1.0--3.1}

\newcommand{\engDiscvsSSSD}{0.5--1.8}

\newcommand{\engLRvsDisc}{0.1--1.3}
\newcommand{\engSSSDbsOne}{1.46}
\newcommand{\engSSSDbsMax}{0.83}

\newcommand{\engMatch}{83--90}
\newcommand{\engStepLR}{1.3}
\newcommand{\engStepGB}{4.4}

\newcommand{\engStepMs}{18.2}
\newcommand{\engTieGap}{0.04}

\newcommand{\engTauAgree}{0.9}
\newcommand{\engCommonN}{107}
\newcommand{\engCommonTotal}{140}
\newcommand{\engCommonLR}{1.4}

\newcommand{\engCommonLRvsDisc}{0.4}
\newcommand{\engAllLRvsSSSD}{0.5--3.1}
\newcommand{\engAllLRvsDisc}{$-0.3$ to $+1.4$}

\newcommand{\engPairsLRwin}{23}
\newcommand{\engPairsN}{24}
\newcommand{\engAllLRaheadDisc}{7}
\newcommand{\engAllConfigs}{8}

\newcommand{\engLLRvsSSSD}{0.5--2.0}

\newcommand{\engLDiscvsSSSD}{0.5--1.7}

\newcommand{\engLLRvsDisc}{$-0.3$ to $+1.4$}
\newcommand{\engLSSSDbsOne}{1.44}
\newcommand{\engLSSSDbsMax}{0.89}

\newcommand{\engLMatch}{89--94}
\newcommand{\engLStepLR}{1.6}
\newcommand{\engLStepGB}{4.3}

\newcommand{\engLTauAgree}{2.3}
\newcommand{\engLCommonN}{113}
\newcommand{\engLCommonTotal}{140}
\newcommand{\engLCommonLR}{0.3}

\newcommand{\engLCommonLRvsDisc}{$-0.5$}

\newcommand{\engCLRvsSSSD}{3.7--4.5}

\newcommand{\engCLRvsDisc}{1.5--3.1}
\newcommand{\engCSSSDbsOne}{2.47}
\newcommand{\engCSSSDbsMax}{1.63}
\newcommand{\engCLRMargin}{3.0}

\newcommand{\engCMatch}{91--94}
\newcommand{\engCStepLR}{-0.1}
\newcommand{\engCStepGB}{3.8}

\newcommand{\engCStepMs}{18.3}

\newcommand{\engCTauAgree}{3.5}
\newcommand{\engCCommonN}{61}
\newcommand{\engCCommonTotal}{70}
\newcommand{\engCCommonLR}{3.8}

\newcommand{\engCCommonLRvsDisc}{1.5}

\newcommand{\buildDiscR}{43--80}
\newcommand{\buildGBR}{308--649}

\newcommand{\buildGBThirtyOverLR}{31--36}
\newcommand{\buildGBThirtyR}{104--223}
\newcommand{\buildGBThirtyUnderGB}{65--66}
\newcommand{\buildLRR}{81--168}

\newcommand{\buildNativeR}{44--87}

\newcommand{\buildQsGBGroupR}{202--453}
\newcommand{\buildQsGBOldOverLR}{3.9--4.0}

\newcommand{\buildQsGBOverLR}{2.5--2.7}

\newcommand{\buildQsGBSaving}{30--35}
\newcommand{\buildQsGBThirtyOldOverLR}{32--37}

\newcommand{\buildQsGBThirtyOverLR}{26--28}
\newcommand{\buildQsGBThirtyR}{100--210}
\newcommand{\buildQsLRR}{78--165}

\newcommand{\ceDiscGain}{$-1.5$ to $+4.0$}

\newcommand{\ceNEight}{210}
\newcommand{\ceNOne}{70}
\newcommand{\cePassEight}{40.5}
\newcommand{\cePassOne}{32.9}
\newcommand{\depthCalA}{0.90--1.03}
\newcommand{\depthCalB}{$-0.08$ to $+0.12$}

\newcommand{\depthCalDeltaMax}{0.03}
\newcommand{\discCEBelowZero}{5}
\newcommand{\discCEGain}{$-1.5$ to $+4.0$}
\newcommand{\discCEShareMed}{18}
\newcommand{\discHEBelowZero}{2}
\newcommand{\discHEGain}{$-0.3$ to $+1.7$}
\newcommand{\discHEShareMed}{28}

\newcommand{\discSBGain}{0.7--2.5}
\newcommand{\discSBShareMed}{37}
\newcommand{\discXferMax}{0.7}
\newcommand{\gbThirtyAboveLR}{20}
\newcommand{\gbThirtyCells}{20}
\newcommand{\gbThirtyCodeAbove}{34}
\newcommand{\gbThirtyCodeCells}{40}
\newcommand{\gbThirtyCodeSigNeg}{2}
\newcommand{\gbThirtyGain}{3.0--7.1}
\newcommand{\gbThirtyOverLR}{0.1--0.9}
\newcommand{\gbThirtyShare}{66}
\newcommand{\gbThirtySigLR}{19}

\newcommand{\gooseCells}{20}
\newcommand{\gooseGain}{$-2.2$ to $+0.6$}
\newcommand{\gooseLRGain}{2.6--6.5}

\newcommand{\gooseStaticBelowLR}{20}

\newcommand{\gooseStaticGain}{$-3.2$ to $+1.1$}

\newcommand{\ovDiscStep}{$-0.4$ to $+0.7$}
\newcommand{\ovDiscTau}{0.6--1.9}
\newcommand{\ovLRstep}{0.5--2.6}
\newcommand{\ovLRstepMed}{1.3}
\newcommand{\ovLRtau}{2.3--3.6}
\newcommand{\ovLRtauMed}{3.0}
\newcommand{\ovLRtput}{0.5--3.1}
\newcommand{\pathDepth}{4}
\newcommand{\pathDepthCalHighDeep}{0.76}
\newcommand{\pathGBhighMin}{0.95}
\newcommand{\pathGooseStaticHigh}{0.87--2.73}
\newcommand{\pathGooseStaticTop}{3}

\newcommand{\pathLRedge}{0.94--0.97}
\newcommand{\pathLRhigh}{0.77--0.97}

\newcommand{\pathMillions}{9.15}
\newcommand{\pathNativeHigh}{0.32--0.62}
\newcommand{\pathPrefixes}{35{,}003}
\newcommand{\pathStride}{4}
\newcommand{\pathTurns}{560}
\newcommand{\qualAgreeDisc}{87.9--93.2}
\newcommand{\qualAgreeEight}{87.1--91.6}

\newcommand{\treeEvalRounds}{13{,}076}
\newcommand{\treeEvalRowsM}{7.1}

\newcommand{\engRBudgetLRvsSSSD}{1.0--3.0}
\newcommand{\engRBudgetLRvsDisc}{0.2--1.7}
\newcommand{\engRBudgetBestOne}{16}
\newcommand{\engRBudgetBestEight}{4}
\newcommand{\engRBudgetSSSDBestEightD}{4}
\newcommand{\engRBudgetSSSDvsARdefEight}{0.99}
\newcommand{\engRBudgetSSSDvsARbestEight}{1.22}
\newcommand{\engRBudgetLRvsARbestEight}{1.24}
\newcommand{\engRAdaptLRvsSSSD}{1.0--2.1}
\newcommand{\engRAdaptLRvsDisc}{0.2--0.8}

\newcommand{\engTConfigs}{10}
\newcommand{\engTGBvsLR}{$-2.3$ to $-0.1$}

\newcommand{\engTGBThirtyvsLR}{$-0.6$ to $+1.2$}
\newcommand{\engTGBThirtyvsDisc}{0.1--2.7}

\newcommand{\engTGBThirtyAheadLR}{5}

\newcommand{\engTGBThirtyTauvsLR}{0.3--1.0}
\newcommand{\engTLRvsDisc}{0.2--2.3}

\newcommand{\engBLlamaBudgetLRvsSSSD}{1.0--3.4}
\newcommand{\engBLlamaBudgetLRvsDisc}{$-0.7$ to $+2.3$}

\newcommand{\engBLlamaBudgetSSSDBestEightD}{8}
\newcommand{\engBLlamaBudgetSSSDvsARdefEight}{1.05}
\newcommand{\engBLlamaBudgetSSSDvsARbestEight}{1.20}
\newcommand{\engBLlamaBudgetLRvsARbestEight}{1.23}
\newcommand{\engBLlamaAdaptLRvsSSSD}{1.1--2.8}
\newcommand{\engBLlamaAdaptLRvsDisc}{$-0.2$ to $+1.9$}

\newcommand{\engBLlamaConfigs}{12}

\newcommand{\engBSmallSixteenFourSSSDvsAR}{1.04--1.07}
\newcommand{\engBSmallSixteenFourLRvsAR}{1.06--1.08}
\newcommand{\engBSmallSixteenFourLRvsSSSD}{1.4--1.6}
\newcommand{\engBSmallSixteenDefLRvsAR}{0.95--0.98}
\newcommand{\engBSmallThirtyTwoMaxVsAR}{0.90}
\newcommand{\engBSmallDTwoLRvsSSSD}{$-1.4$ to $-0.1$}

\newcommand{\engKLRvsSSSD}{2.4--3.3}
\newcommand{\engKLRvsDisc}{1.2--2.6}
\newcommand{\engKDiscvsSSSD}{0.7--1.2}

\newcommand{\engKLRvsARbsOne}{2.39}
\newcommand{\engKLRvsARbsEight}{1.71}

\newcommand{\engKCommonN}{64}
\newcommand{\engKCommonTotal}{70}
\newcommand{\engKCommonLR}{2.3}
\newcommand{\engKCommonLRvsDisc}{1.1}
\newcommand{\engKBothLRvsSSSD}{2.4--4.5}
\newcommand{\engKBothLRvsDisc}{1.2--3.1}

\newcommand{\engHLRvsSSSD}{1.5--2.5}
\newcommand{\engHLRvsDisc}{0.9--1.5}
\newcommand{\engHDiscvsSSSD}{0.1--1.4}
\newcommand{\engHLRDiscClear}{4}

\newcommand{\engHConfigs}{4}

\newcommand{\engHQwenCommonN}{72}
\newcommand{\engHQwenCommonTotal}{82}
\newcommand{\engHQwenCommonLR}{1.7}
\newcommand{\engHQwenCommonLRvsDisc}{1.3}
\newcommand{\engHLlamaCommonN}{75}

\newcommand{\engHLlamaCommonLR}{2.1}
\newcommand{\engHLlamaCommonLRvsDisc}{1.6}
\newcommand{\engHPassQwenOneAR}{79.3}

\newcommand{\engHPassQwenEightAR}{78.7}

\newcommand{\engHPassLlamaOneAR}{74.4}

\newcommand{\engHPassLlamaEightAR}{70.1}
\newcommand{\engHPassLlamaEightSpec}{69.5}

\usepackage{url}
\usepackage{amsmath,amssymb,amsthm}
\usepackage{booktabs}
\usepackage{etoolbox}
\AtBeginEnvironment{table}{\setlength{\abovecaptionskip}{0pt}\setlength{\belowcaptionskip}{5pt}}
\usepackage{graphicx}
\usepackage{xcolor}
\usepackage{multirow}
\usepackage{enumitem}
\usepackage{array}
\usepackage{algorithm}
\usepackage{algpseudocode}
\usepackage{hyperref}
\definecolor{paperlink}{HTML}{183F8A}
\hypersetup{colorlinks=true,allcolors=paperlink,pdfborder={0 0 0}}

\newtheorem{theorem}{Theorem}
\newtheorem{proposition}{Proposition}
\newtheorem{lemma}{Lemma}
\newtheorem{corollary}{Corollary}
\theoremstyle{definition}

\newcommand{\cT}{\mathcal{T}}
\newcommand{\cC}{\mathcal{C}}
\newcommand{\hP}{\widehat{P}}
\newcommand{\hp}{\widehat{p}}
\newcommand{\rpath}{\operatorname{path}}
\newcommand{\ours}{CalTree}

\newif\ifrevhl
\revhlfalse
\newcommand{\hladd}[1]{\ifrevhl\textcolor{blue}{#1}\else#1\fi}

\title{Frequencies Rank, Probabilities Allocate:\\Calibrated Draft Trees for Drafter-Free\\Speculative Decoding}

\iclrfinalcopy
\author{%
  Chenyu Wang$^{1,2,}$\thanks{Equal contribution.}\hphantom{$^{\ast}$}\qquad
  Yi Liu$^{3,}$\footnotemark[1]\hphantom{$^{\ast}$}\qquad
  Baoqing Li$^{1}$\qquad
  Min Tu$^{1,4}$\\
  \normalfont $^{1}$Shanghai Institute of Microsystem and Information Technology, Chinese Academy of Sciences\\
  \normalfont $^{2}$University of Chinese Academy of Sciences\quad $^{3}$Independent Researcher\\
  \normalfont $^{4}$Materials Genome Institute, Shanghai University}

\begin{document}

\maketitle

\begin{abstract}
\hladd{Drafter-free speculative decoding verifies trees of continuations retrieved from the prompt, the output so far, or a datastore, needing no draft model and working with any target. It allocates each tree by retrieval scores, such as n-gram frequencies, that only rank candidates. We show that ranking is not enough: over all candidate trees, best-first allocation is invariant to a continuous, strictly increasing transformation of edge scores if and only if it is a power map; scores that order every set of siblings correctly can still lose a factor of $K$ in expected accepted draft tokens; and errors of conditional acceptance probabilities along root paths bound the loss. Motivated by source- and depth-dependent miscalibration of retrieval frequencies on real traces, we introduce \ours{}-LR, a 29-parameter acceptance model fitted on annotation-free replays of the target's own generations, over retrieval and request-local evidence. Because it learns acceptance rather than tuning a rule to one metric and workload, it transfers: a Qwen2.5-7B scorer applied unchanged to four other targets changes its gain by \transferDelta{} points, and a chat-fitted scorer carries to code, whereas source and depth discounts tuned per budget keep only a median \discHEShareMed\% of \ours{}-LR's gain on HumanEval and \discCEShareMed\% on CanItEdit, against \discSBShareMed\% on Spec-Bench, falling below SSSD in up to \discCEBelowZero{} of $20$ settings. On five targets from 1.5B to 32B parameters, \ours{}-LR generates \lrAll\% more tokens per verification pass than SSSD on Spec-Bench and \ceLR\% more on copy-heavy code editing, at every tested budget and target. Discounts tuned for this metric at each budget on the same replays recover \discShare\% of the Spec-Bench gain, and normalizing \ours{}'s probabilities over the retrieved siblings keeps their order but forfeits \sibLossAll{} points. In our main SGLang runs, \ours{}-LR is faster than SSSD in \engPairsLRwin{} of \engPairsN{} paired Spec-Bench runs (by \engAllLRvsSSSD\% per load) and by \engKBothLRvsSSSD\% on code editing, where it stays \engKBothLRvsDisc\% ahead of the tuned discounts (faster in every run); on Spec-Bench the discounts, which build trees at native cost, recover much of the gain (\ours{}-LR changes throughput by \engAllLRvsDisc\% relative to them), and full-workload outputs are not always token-identical to autoregressive decoding.}
\end{abstract}

\section{Introduction}
\label{sec:intro}

Speculative decoding accelerates autoregressive generation by drafting several future tokens cheaply and verifying them in a single forward pass of the target model~\citep{leviathan2023fast,chen2023accelerating,stern2018blockwise}. Drafts can come from auxiliary heads or a small drafter trained to imitate the target~\citep{cai2024medusa,li2024eagle,li2025eagle3}, or, without training a draft model, from text that already exists: the prompt and the output generated so far~\citep{saxena2023pld,yang2023llma,hu2025samdecoding}, a datastore of past generations~\citep{he2024rest,oliaro2025suffixdecoding}, or both~\citep{marzollo2026sssd}. Such \emph{drafter-free} proposers need no draft model, work with any target, and are deployed in production serving engines; on repetitive workloads such as retrieval-augmented generation, summarization, code editing, and agents, they rival drafter-based methods~\citep{oliaro2025suffixdecoding}.

\begin{figure}[t]
\centering
\includegraphics[width=\linewidth]{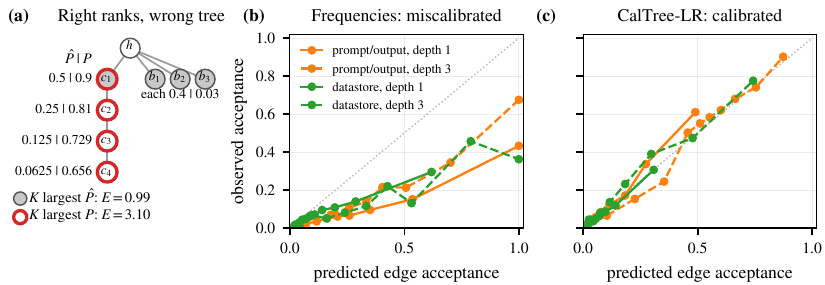}
\caption{\textbf{Ranking siblings correctly is not enough to allocate a draft tree.} (a) A $K=4$ instance of Proposition~\ref{prop:rankpoor}; each node shows the product of edge scores $\hP$ and the acceptance probability $P$. The scores order every set of siblings as the true probabilities do, but their products shrink along the copy run $c_1\to c_4$, so best-first allocation on $\hP$ (shaded) expects about a third of the tokens the copy run (outlined) yields. (b, c) Predicted versus observed acceptance of single-source edges at depths $1$ and $3$ that the verifier compared, each in the score's own trees: frequency ratios (b) and \ours{}-LR (c); Qwen2.5-7B, Spec-Bench, $D=16$.}
\label{fig:overview}
\end{figure}

Every tree-based proposer faces the same decision each round: which of its candidate tokens to place in a verification tree of \hladd{at most $K$ draft tokens (non-root nodes)}~\citep{miao2024specinfer}. Drafter-based systems decide with the drafter's probabilities~\citep{li2024eagle2,svirschevski2024specexec,wang2025opttree}, which recent work calibrates into acceptance estimates~\citep{wang2026taps,zhou2026treespark}. Drafter-free systems have no drafter probabilities. They decide with retrieval scores: frequency ratios multiplied along paths~\citep{oliaro2025suffixdecoding}, source-specific discounts~\citep{marzollo2026sssd}, or source-level acceptance rates~\citep{jin2026goose}. These scores \emph{rank} candidates but need not estimate acceptance on a common scale, leaving open a question: \emph{what must a score get right for the draft tree to be good?}

\textbf{Ranking is not allocation.} We prove that best-first allocation---which is optimal when scores are the true conditional acceptance probabilities~\citep{chen2024sequoia,oliaro2025suffixdecoding}---is invariant, over all candidate trees, to a transformation of edge scores if and only if the transformation is a power map $p\mapsto p^{\alpha}$ (Theorem~\ref{thm:power}). Every strictly increasing transformation preserves the order of siblings, but only this one-parameter family preserves every tree. We also construct scores that order every set of siblings correctly yet lose a factor of $K$ in expected accepted draft tokens (Proposition~\ref{prop:rankpoor}, Figure~\ref{fig:overview}a), and we bound the loss of any score by its edge-probability errors along root paths, up to a power map (Proposition~\ref{prop:regret}). The bound points to where drafter-free scores can fail: deep edges, where errors compound, and comparisons across retrieval sources on unrelated scales.

\textbf{Measured miscalibration.} On Spec-Bench traces of five targets~\citep{xia2024specbench}, frequency scores fail in exactly these places (Figure~\ref{fig:overview}b): at depth $\ge3$, a candidate that is the only continuation its source retrieves (frequency ratio $1$) is accepted \qOneTrieThree\% of the time when it comes from the request's own text but \qOneDsThree\% when it comes from a datastore. An oracle that promotes the target's next token among the \emph{same} retrieved candidates would cut verification passes by \oracleCut\%, far more than current scores do.

\textbf{Learning acceptance from replays.} Because the chain rule makes the product of conditional acceptance probabilities the probability that a node is accepted, best-first allocation with the true conditional probabilities is optimal for a fixed candidate tree and budget (Lemma~\ref{lem:bestfirst}). We estimate them. Replaying held-out generations of the target yields, at every true prefix, a label for every retrieved candidate---whether it equals the next token---at no annotation cost. We fit a small calibrated model over evidence that any drafter-free proposer can compute: per-source retrieval statistics, cross-source agreement, request-local repetition, and the length of the longest earlier context that a candidate would continue, computed online with a suffix automaton~\citep{blumer1985smallest}.

\textbf{Contributions.}
\begin{itemize}[leftmargin=*,itemsep=1pt,topsep=2pt]
\item \hladd{\textbf{Theory.} Over all candidate trees, best-first allocation is invariant to a continuous, strictly increasing edge-score map iff it is a power map; scores that rank every sibling set correctly can still lose a factor of $K$; and single-round loss is bounded by conditional-probability errors along root paths (Section~\ref{sec:theory}).}
\item \textbf{Diagnosis.} On real traces, retrieval frequencies relate to acceptance through source and depth in ways that no power map can absorb (Section~\ref{sec:diagnosis}).
\item \hladd{\textbf{Method.} \ours{}-LR, a 29-parameter acceptance model over retrieval and request-local evidence, fitted on self-labeled replays of the target's own generations (Section~\ref{sec:method}).}
\item \hladd{\textbf{Controlled evidence.} With retrieval fixed, budget-tuned source and depth discounts recover \discShare\% of \ours{}-LR's gain, and normalizing its probabilities over retrieved siblings keeps every order but loses \sibLossAll{} points (Sections~\ref{sec:main}--\ref{sec:ablation}).}
\item \hladd{\textbf{Generalization.} Because \ours{} learns acceptance rather than tuning a rule to one metric and workload, its scorer transfers: a Qwen2.5-7B scorer applied unchanged to four other targets (1.5B--32B) changes their gain by \transferDelta{} points relative to their own fits, and a chat-fitted scorer carries to code, whereas budget-tuned discounts keep only a median \discHEShareMed\% and \discCEShareMed\% of \ours{}-LR's gain on HumanEval and CanItEdit against \discSBShareMed\% on Spec-Bench, falling below SSSD in up to \discCEBelowZero{} of $20$ settings (Section~\ref{sec:ablation}, Appendix~\ref{app:labels}).}
\item \hladd{\textbf{Results.} In exact replay on five targets (1.5B--32B), \ours{}-LR raises tokens per verification pass over SSSD by \lrAll\% on Spec-Bench and \ceLR\% on code editing; in the main SGLang~\citep{zheng2024sglang} runs on two targets it raises throughput over SSSD by \engAllLRvsSSSD\% and \engKBothLRvsSSSD\%, and changes it by \engAllLRvsDisc\% and \engKBothLRvsDisc\% relative to budget-tuned discounts, with outputs not always token-identical to autoregressive decoding (Section~\ref{sec:engine}).}
\end{itemize}

\section{What a draft tree needs from its scores}
\label{sec:theory}

\subsection{Setup}
Let $h$ be the verified prefix and $y_1,y_2,\dots$ the continuation the target would produce greedily. A proposer returns a \emph{candidate tree} $\cC$ rooted at $h$ whose nodes are tokens; siblings are distinct tokens. A draft tree $\cT\subseteq\cC$ is \emph{ancestor-closed} and has at most $K$ non-root nodes, over which all sums and orderings of $\cT$ below range. Greedy verification emits the longest root path in $\cT$ matching $y$, then one more target token. Thus a node $u$ at depth $d$ is accepted iff its path spells $y_{1:d}$. This analysis assumes the same greedy choice at each shared prefix, including tie-breaking. Replay fixes $y$ by construction. In serving, rounding can change the argmax and hence the continuation (Appendix~\ref{app:engine-code}). For an edge $e$ entering $u$, let
\begin{equation}
p_e=\Pr\big[u\text{ accepted}\mid\text{parent of }u\text{ accepted}\big],\qquad P(u)=\Pr[u\text{ accepted}]=\prod_{e\in\rpath(u)}p_e ,
\label{eq:chain}
\end{equation}
where the product is the chain rule, since a node can only be accepted if its parent is. As at most one node per depth is accepted, the number of accepted draft tokens is $A(\cT)=\sum_{u\in\cT}\mathbf{1}[u\text{ accepted}]$ and
\begin{equation}
E(\cT)=\mathbb{E}[A(\cT)]=\sum_{u\in\cT}P(u).
\label{eq:expect}
\end{equation}
Probabilities describe uncertainty about the greedy continuation $y$ given the evidence the proposer observes, not sampling by the target. A \emph{score} is any assignment $\hp_e\in(0,1]$; it induces $\hP(u)=\prod_{e\in\rpath(u)}\hp_e$ and $\widehat{E}(\cT)=\sum_{u\in\cT}\hP(u)$. Frequency ratios $q_e=f(\text{child})/f(\text{parent})$ in a retrieval trie are one such score; SuffixDecoding multiplies them along paths~\citep{oliaro2025suffixdecoding}.

\begin{lemma}[Best-first allocation]
\label{lem:bestfirst}
Since $\hP$ is non-increasing along every root path, the $K$ non-root nodes with the largest $\hP$ (all, if fewer; ties broken by a fixed order that prefers shallower nodes) form an ancestor-closed tree that maximizes $\widehat E$, and best-first expansion by $\hP$ returns it.
\end{lemma}
This is standard~\citep{chen2024sequoia,oliaro2025suffixdecoding}; it makes the allocation a function of the \emph{order} of $\hP$ over all nodes---across depths and branches, not only among siblings.

\subsection{Allocation is invariant only to power maps}
Consider a transformation $g$ applied to every edge score. Sibling order is preserved by every strictly increasing $g$. Allocation is much more demanding.

\begin{theorem}[Power-map characterization]
\label{thm:power}
Let $g:(0,1]\to(0,1]$ be continuous and strictly increasing. Best-first allocation with scores $g(\hp_e)$ selects the same tree as with $\hp_e$ for every candidate tree, every score assignment, and every budget $K$ if and only if $g(p)=p^{\alpha}$ for some $\alpha>0$. Candidate trees with three non-root nodes and $K=2$ already separate every other $g$.
\end{theorem}
The proof (Appendix~\ref{app:proofs}) reduces invariance on a two-edge path versus a single edge to Cauchy's multiplicative equation $g(xy)=g(x)g(y)$. Two consequences frame the rest of the paper.

\begin{corollary}[Depth discounts]
\label{cor:depth}
A calibration of frequencies $\hp_e=c(q_e)$ changes the allocation of raw frequency products only through its departure from a power map. For the logistic family $c(q)=\sigma(b+a\log q)$ with $a>0$, $\log\hP(u)=d_u\,b+\sum_{e\in\rpath(u)}\big[a\log q_e-\log(1+e^{b}q_e^{a})\big]$: a power map, plus a depth-proportional offset, plus a per-edge saturation term.
\end{corollary}

\begin{corollary}[Fusing sources]
\label{cor:fusion}
Suppose candidates come from sources $s$ whose raw scores relate to the true conditional probabilities by continuous, strictly increasing maps onto $(0,1)$, $p_e=f_s(r_e)$. For continuous, strictly increasing $\psi_s$ with values in $(0,1]$, ranking nodes by products of $\psi_s(r_e)$ yields the optimal allocation for every candidate tree iff $\psi_s=f_s^{\alpha}$ with a common $\alpha>0$. In particular, a fixed multiplicative discount per source~\citep{marzollo2026sssd} is optimal on every candidate tree only if the discounted scores equal the conditional probabilities up to a common power.
\end{corollary}

\subsection{Ranking accuracy does not bound allocation loss}
\begin{proposition}[Ranking-perfect, allocation-poor]
\label{prop:rankpoor}
For every $K\ge2$ and $\varepsilon>0$ there is a candidate tree and a score that orders every set of siblings exactly as the true probabilities do, such that best-first allocation with the score achieves $E(\widehat\cT)\le(1+\varepsilon)\,E(\cT^\star)/K$, where $\cT^\star$ is optimal.
\end{proposition}
The instance is a copy run (Figure~\ref{fig:overview}a): a chain of edges that the target will almost surely accept, scored only moderately above unrelated root candidates. Best-first spends the budget on the root candidates because the chain's score products decay much faster than its acceptance probabilities. It is a worst case, not a predicted $K$-fold loss; Section~\ref{sec:diagnosis} finds both ingredients in real traces.

\subsection{Probability errors control allocation loss}
\begin{proposition}[Regret bound]
\label{prop:regret}
Let $\widehat\cT$ be the best-first tree under $\hP$ and $\cT^\star$ an optimal tree under $P$ with the same budget. Then, for every $\alpha>0$,
\begin{equation}
E(\cT^\star)-E(\widehat\cT)\;\le\;\sum_{u\in\cT^\star\triangle\widehat\cT}\big|\hP(u)^{\alpha}-P(u)\big|,
\qquad
\big|\hP(u)^{\alpha}-P(u)\big|\;\le\;\sum_{e\in\rpath(u)}\big|\hp_e^{\alpha}-p_e\big| .
\label{eq:regret}
\end{equation}
\end{proposition}
Only nodes in the symmetric difference of the two trees contribute, and conditional-probability errors accumulate along their paths. The bound concerns single-round allocation at a fixed budget, is sufficient rather than necessary for good allocation, and gives no statistical guarantee for a learned scorer; within source-wise monotone edge maps, optimality on every candidate tree requires probabilities accurate up to a common power \emph{conditionally on the parent being accepted}, at every depth and across sources (Corollary~\ref{cor:fusion})---exactly where frequencies fail. Binned calibration error does not certify the pointwise errors in the bound, so we also evaluate allocation directly (Section~\ref{sec:main}).

\section{Learning calibrated acceptance}
\label{sec:method}

\begin{figure}[t]
\centering
\includegraphics[width=\linewidth]{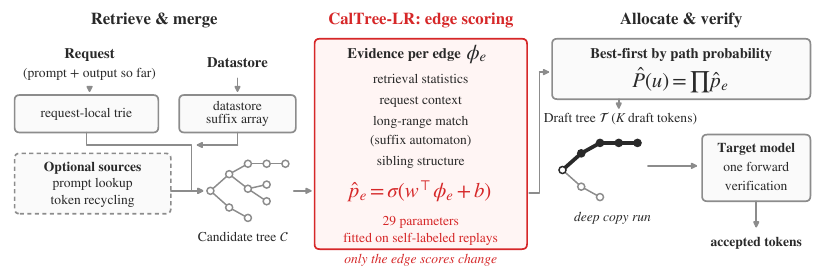}
\caption{\textbf{Method overview (Section~\ref{sec:method}): \ours{} changes edge scoring, not retrieval, the allocator, or verification.} Algorithm~\ref{alg:caltree} (Appendix~\ref{app:features}) gives one decoding step.}
\label{fig:pipeline}
\end{figure}

\ours{} replaces a proposer's edge scores by an estimate $\hp_e$ of the conditional acceptance probability in~\eqref{eq:chain}, keeping retrieval, candidate merging, the allocator, and verification (Figure~\ref{fig:pipeline}). A token proposed at a parent by several sources or matched orders is one edge with pooled evidence.

\textbf{Evidence.} The feature vector $\phi_e$ uses only quantities that a drafter-free proposer already has or maintains incrementally, in four groups (all $28$ in Appendix~\ref{app:features}; cost in Section~\ref{sec:engine}):
\begin{itemize}[leftmargin=*,itemsep=0pt,topsep=1pt]
\item \emph{Retrieval}: which sources propose the token; for the request-local prompt/output index and the datastore, the frequency ratio $q_e$, parent support $Z_e$ (log scale), and matched order; when enabled, prompt-lookup match length and chain position and token-recycling rank and log-probability; the number of sources; the depth.
\item \emph{Request context}: how often the token occurred in the verified prefix and drafted path (a cache-model signal;~\citealp{kuhn1990cache}), whether it never did, and the distance since it last did.
\item \emph{Long-range match}: with an online suffix automaton over the verified prefix~\citep{blumer1985smallest}, walked along the drafted path, the length $\ell_e$ of the longest suffix of prefix-plus-path that occurred earlier, the length $L_e\le\ell_e$ of the longest such suffix that was followed by the candidate, and the number of distinct tokens that followed it. Unlike trie matches, which proposers cap at a few tokens, $L_e$ is uncapped and grows along a copy run, so a deep edge inside the run carries the evidence that its shallow counterpart would carry once the parent is verified.
\item \emph{Sibling structure}: the entropy of the child counts of the trie and of the datastore at the parent.
\end{itemize}

\textbf{Self-labeled supervision.} Labels come from replaying the target's greedy generations through the proposer. The generations are split in two folds; generations of one fold are replayed against a datastore built from the other, so no replayed text is retrieved from itself. \emph{Stage~1}: at every true prefix, every first-level candidate is labeled by whether it equals the next token (negatives subsampled at rate $1/4$, reweighted). \emph{Stage~2}: trees are built with the stage-1 model, and every edge in them whose parent is accepted during verification---the event that~\eqref{eq:chain} conditions on---is labeled at every depth. Maximum likelihood thus targets conditional acceptance on the edges these trees visit, not on unvisited edges; calibration in the final trees is checked separately (Section~\ref{sec:diagnosis}).

\textbf{Model.} \ours{}-LR is $\hp_e=\sigma(w^\top\phi_e+b)$ with $29$ parameters, fitted by $\ell_2$-regularized Newton steps on the weighted log-likelihood (settings in Appendix~\ref{app:labels}); we check its calibration per depth and source on held-out tasks (Section~\ref{sec:diagnosis}). Computing its evidence roughly doubles the CPU time of SSSD's tree builder (Section~\ref{sec:engine}). \ours{}-GB replaces the linear logit by $300$ gradient-boosted trees over the same features~\citep{friedman2001greedy,pedregosa2011scikit}; it measures how much the evidence supports beyond a linear model. Neither model sees the target's weights or hidden states, nor its logits unless the optional token-recycling source supplies them.

\section{Experiments}
\label{sec:experiments}

\subsection{Setup}
\label{sec:setup}
\textbf{Targets and data.} Our five targets are Qwen2.5-1.5B/7B-Instruct~\citep{qwen2025qwen25}, Llama-3.1-8B-Instruct~\citep{grattafiori2024llama3}, and Qwen3-8B/32B in non-thinking mode~\citep{yang2025qwen3}, decoding greedily up to $1024$ new tokens. Evaluation uses all $480$ Spec-Bench questions~\citep{xia2024specbench}---$80$ each of translation, summarization, question answering, mathematical reasoning, retrieval-augmented generation, and multi-turn MT-Bench~\citep{zheng2023mtbench}---for $560$ turns per target. Each target's datastore holds its greedy completions of $2048$ ShareGPT prompts filtered against the evaluation turns (\dsTokens{}M tokens including prompts; Appendix~\ref{app:replay}). The same completions supply the training labels (Section~\ref{sec:method}); evaluation text is never used for fitting. We also replay HumanEval's $164$ function-completion problems~\citep{chen2021codex} and CanItEdit's $105$ editing problems under both instruction styles~\citep{cassano2023canitedit}, with the same models and datastores.

\textbf{Proposer.} We reimplement the retrieval rules of SSSD~\citep{marzollo2026sssd} as it runs in SGLang~\citep{zheng2024sglang}: a request-local trie of $8$-token windows over prompt and output and a suffix array over the datastore, both queried with short suffixes of the verified prefix (Appendix~\ref{app:replay}). The tree budget $D=K+1$ (nodes per request, including the root) also sets the datastore continuation length and the per-node fan-out by SSSD's rule; $D\in\{4,8,16,32\}$ covers the sizes SSSD chooses on an A100 for batch sizes $32$, $16$, $8$, and $1$. On the checked prefixes, SSSD's C++ extension and our replay retrieve identical candidates, and our C++ implementation of \ours{}-LR reproduces every feature and edge probability to within \cppMaxDelta{} (Appendix~\ref{app:replay}).

\textbf{Scores.} We compare scoring rules on SSSD's candidates: at a given prefix and budget, all scores see the same candidate tree, although the prefixes they reach can differ. \emph{Native}: SSSD's source-discounted priorities. \emph{Frequency}: products along paths of each edge's largest frequency ratio over sources, a SuffixDecoding-style control, not the complete system~\citep{oliaro2025suffixdecoding}; unlike native priorities, it maximizes over sources before multiplying, without discounts. \emph{Iso}: a frequency-only calibration---isotonic regression~\citep{zadrozny2002transforming} of each source's frequency ratio, separately per source and depth ($1,2,3,\ge4$) and maximized over sources at each edge, fitted on the same labels as \ours{}. \emph{Tuned discounts}: native priorities multiplied along the path by one factor per source and depth group, tuned for $\tau$ itself at each budget on the replays that supply \ours{}'s labels (Appendix~\ref{app:labels}). \emph{Oracle}: native priorities with the target's next token promoted whenever retrieved, so every round accepts as much as its candidates allow (a round-wise reference, not a pass-minimal policy).

\textbf{Metrics.} Replaying the stored greedy traces measures acceptance exactly. We report $\tau$, total generated tokens over total verification passes (target forwards, each also emitting one token of the target's own), and its relative gain over native SSSD; as all methods emit identical tokens, the $\tau$ ratio is the inverse ratio of their passes. Paired $95\%$ bootstrap intervals resample questions ($2000$ replicates).

\subsection{Frequencies are miscalibrated where it matters}
\label{sec:diagnosis}
We examine the edges that each score placed in its trees and that the verifier compared, i.e., whose parent was accepted---the population that~\eqref{eq:chain} conditions on. These populations differ between scores, so calibration statistics diagnose each score on its own trees rather than compare predictors on common edges. Three observations hold for all five targets (Figure~\ref{fig:overview}b,c; Appendix~\ref{app:calibration}).

\emph{Equal frequencies, unequal acceptance.} A candidate that is the only continuation its source retrieves ($q=1$) is accepted \qOneTrieOne\% of the time at depth~$1$ and \qOneTrieThree\% at depth $\ge3$ when it comes from the request's own text, but only \qOneDsOne\% and \qOneDsThree\% when it comes from the datastore. Such edges are \qOneShare\% of compared request-local edges, so frequency alone cannot distinguish them. No power map of frequencies reconciles the sources (Corollary~\ref{cor:fusion}), and depth calls for Corollary~\ref{cor:depth}'s offset.

\emph{Acceptance rises along the path.} On \ours{}-LR's compared edges, conditional acceptance grows from \accDepthOne\% at depth~$1$ to \accDepthFour\% at depth $\ge4$, consistent with copy runs among accepted paths. Frequency ratios overestimate acceptance at every depth (expected calibration error \eceFreq).

\emph{Calibration is learnable from replays.} \ours{}-LR, fitted on ShareGPT and evaluated on Spec-Bench, has an expected calibration error of \eceLR{} overall and at most \eceLRdepth{} in each depth group ($1,2,3,\ge4$), for every target. Iso reaches \eceIso{} but still overestimates acceptance at depths $2$ and $3$ for every target; a maximum of separately fitted maps need not be calibrated.

\subsection{Calibrated trees accept more drafts}
\label{sec:main}
\begin{figure}[t]
\centering
\includegraphics[width=\linewidth]{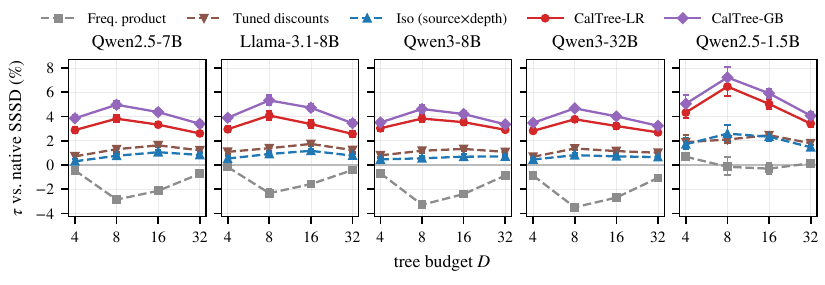}
\caption{\textbf{\ours{} generates more tokens per verification pass at every budget and target.} Gain in $\tau$ over native SSSD with retrieval fixed at each prefix and budget (\%; Spec-Bench, $560$ turns per target; $D$ counts the root), with $95\%$ bootstrap intervals over questions; values in Table~\ref{tab:specbench}.}
\label{fig:budget}
\end{figure}
\textbf{Spec-Bench.} \ours{}-LR raises $\tau$ over native SSSD by \lrAll\% at every budget and for every target (Figure~\ref{fig:budget}), with $95\%$ intervals of half-width \ciHalf{} points. Frequency products are mostly worse than native priorities (\freqRange\%), and isotonic calibration of frequencies per source and depth recovers \isoRange\%, which is \isoShare\% of \ours{}'s gain in the same setting. Budget-tuned discounts gain \discRange\%, \discShare\% of \ours{}-LR's gain; the tested search does not exhaust this family. \hladd{We compare the two in serving throughput (Section~\ref{sec:engine}) and across workloads (Section~\ref{sec:ablation}).} \ours{}-GB, on the same evidence, adds another \gbOverLR{} percentage points at every budget and target. Relative to the round-wise oracle, \ours{}-LR closes \gapClosed\% of the gap in $\tau$ from native SSSD.

\textbf{Across tasks and domains.} At $D=16$, every Spec-Bench category improves for every target, from \catMin\% on \catMinName{} to \catMax\% on \catMaxName{} (Appendix~\ref{app:categories}), and the ShareGPT-fitted models and datastores carry over unchanged to code (Table~\ref{tab:workloads}, Appendix~\ref{app:humaneval}). On HumanEval, \ours{}-LR gains \heLR\% across budgets while frequency products lose up to \heFreqWorst\%. CanItEdit's outputs largely overlap the prompt (\ceCopy\% of their tokens lie in $8$-grams of it, against \sbCopy\% on Spec-Bench): native SSSD already generates \ceTau{} tokens per pass at $D=16$, and across budgets \ours{}-LR raises $\tau$ by a further \ceLR\%, most at $D=8$ for every target. Frequency products gain there too (\ceFreq\%), consistent with less discounting of copy runs, but \ours{}-LR beats them and Iso (\ceIso\%) at every budget and target.

\begin{table}[t]
\centering
\small
\caption{\textbf{Chat-fitted scores transfer to code without refitting.} At $D=16$, $\tau$ is native SSSD's tokens per verification pass and the other columns are gains in $\tau$ (\%) of Iso and \ours{}-LR/-GB; models and datastores are from ShareGPT; bold: best per target and workload.}
\label{tab:workloads}
\setlength{\tabcolsep}{4pt}
\begin{tabular}{@{}lrrrrrrrrrrrr@{}}
\toprule
 & \multicolumn{4}{c}{Spec-Bench} & \multicolumn{4}{c}{HumanEval} & \multicolumn{4}{c}{CanItEdit} \\
\cmidrule(lr){2-5}\cmidrule(lr){6-9}\cmidrule(lr){10-13}
Target & $\tau$ & Iso & LR & GB & $\tau$ & Iso & LR & GB & $\tau$ & Iso & LR & GB \\
\midrule
Qwen2.5-7B & 1.92 & $+1.1$ & $+3.3$ & $\boldsymbol{+4.4}$ & 2.12 & $+0.9$ & $+3.7$ & $\boldsymbol{+4.6}$ & 3.25 & $+3.7$ & $+8.8$ & $\boldsymbol{+9.4}$ \\
Llama-3.1-8B & 2.02 & $+1.2$ & $+3.4$ & $\boldsymbol{+4.7}$ & 2.26 & $+1.2$ & $+3.7$ & $\boldsymbol{+5.2}$ & 3.18 & $+3.6$ & $+7.7$ & $\boldsymbol{+8.7}$ \\
Qwen3-8B & 1.87 & $+0.7$ & $+3.5$ & $\boldsymbol{+4.2}$ & 2.15 & $+1.1$ & $+4.2$ & $\boldsymbol{+4.8}$ & 3.26 & $+3.6$ & $+8.8$ & $\boldsymbol{+8.9}$ \\
Qwen3-32B & 1.76 & $+0.7$ & $+3.2$ & $\boldsymbol{+4.0}$ & 2.19 & $+0.9$ & $+3.7$ & $\boldsymbol{+4.0}$ & 3.09 & $+2.7$ & $\boldsymbol{+8.4}$ & $+8.3$ \\
Qwen2.5-1.5B & 2.51 & $+2.3$ & $+5.0$ & $\boldsymbol{+5.9}$ & 2.17 & $+1.0$ & $+3.9$ & $\boldsymbol{+4.6}$ & 4.66 & $+9.4$ & $+15.4$ & $\boldsymbol{+15.6}$ \\
\bottomrule
\end{tabular}

\end{table}

\subsection{Allocation, not ranking}
\label{sec:ablation}
\begin{table}[t]
\centering
\small
\caption{\textbf{Power maps preserve trees. Sibling normalization keeps sibling order but loses most of the gain.} Qwen2.5-7B on Spec-Bench: gain in $\tau$ over native SSSD (\%) of \ours{}-LR under transforms preserving sibling order (left, normalization uses the sum over retrieved siblings) and refitted on feature subsets (right). Differences use unrounded gains.}
\label{tab:ablation}
\begin{tabular}{@{}lccc@{\hspace{1.2em}}lccc@{}}
\toprule
Transform of $\hat p$ & $D{=}4$ & $D{=}8$ & $D{=}16$ & Features & $D{=}4$ & $D{=}8$ & $D{=}16$ \\
\cmidrule(r){1-4}\cmidrule(l){5-8}
calibrated $\hat p$ & $+2.9$ & $+3.8$ & $+3.3$ & all features & $+2.9$ & $+3.8$ & $+3.3$ \\
power $\hat p^{0.5}$ or $\hat p^{2}$ & $+2.9$ & $+3.8$ & $+3.3$ & retrieval only & $+0.9$ & $+1.7$ & $+1.1$ \\
normalized over siblings & $+1.4$ & $-0.7$ & $+0.3$ & retrieval only, normalized & $0.0$ & $-1.8$ & $-1.2$ \\
temperature $T{=}0.5$ & $+2.6$ & $+2.5$ & $+2.6$ & $-$ request context & $+2.6$ & $+3.6$ & $+3.1$ \\
temperature $T{=}1.4$ & $+2.7$ & $+3.9$ & $+3.3$ & $-$ long-range match & $+2.3$ & $+3.4$ & $+3.0$ \\
depth exponent $0.8^{d-1}$ & $+2.8$ & $+3.1$ & $+2.7$ & $-$ sibling structure & $+2.8$ & $+3.7$ & $+3.2$ \\
depth exponent $1.1^{d-1}$ & $+2.9$ & $+3.9$ & $+3.4$ & $-$ retrieval & $-1.4$ & $-0.2$ & $-0.5$ \\
\bottomrule
\end{tabular}

\end{table}
Raising $\hp$ to the power $0.5$ or $2$ reproduces every verification pass exactly, as Theorem~\ref{thm:power} guarantees, whereas the tested non-power transformations change the trees (Table~\ref{tab:ablation}; all settings in Table~\ref{tab:transforms}): rescaling the logits by a temperature, $\sigma(z/T)$, which keeps the order of all edges, moves the gain by \tempDiff{} points, and depth-dependent exponents, $\hp^{\,\gamma^{d-1}}$, which keep the order of every set of siblings, by \dpowDiff{} points; the calibrated scores are at or near the best of either family.

\textbf{Learned rankings are not enough either.} Normalizing \ours{}'s probabilities over each set of retrieved siblings keeps every sibling order but forces the retrieved siblings to carry unit mass, whereas their true acceptance probabilities sum to at most one, the rest belonging to unretrieved tokens (a bound our independent estimates do not enforce). It removes \sibLoss{} points of the gain on Qwen2.5-7B, leaving \sibGain\% (Table~\ref{tab:ablation}), and \sibLossAll{} points across the five targets at $D\in\{4,8,16\}$. In the crossed ablation (Table~\ref{tab:ablation}), keeping the learned scale rather than normalizing adds \scaleEffect{} points with either feature set, and evidence beyond retrieval statistics adds \evidenceEffect{} points at either scale: sibling order alone is insufficient, though this does not show that calibration alone explains the gain.

\textbf{Where the extra tokens come from.} Relative to native SSSD at $D=16$, \ours{}-LR raises the share of rounds that accept at least one draft token by \lenFirst{} points and makes full-depth runs of \lenMaxDepth{} accepted tokens \lenTopRatio{} times as frequent, while the shares for the middle thresholds $k=3$--$5$ move by at most \lenMid{} points (Appendix~\ref{app:lengths}). Full-depth runs copy request-local text, and their increase is consistent with the failure mode of Proposition~\ref{prop:rankpoor}; depth-aware isotonic calibration already recovers most of it (\lenIsoTop\% of \ours{}'s gain). At the first position, sources compete on unrelated scales (Corollary~\ref{cor:fusion}), and Iso obtains at most \lenIsoFirst\% of the gain.

\textbf{What the evidence adds.} On Qwen2.5-7B ($D\le16$), logistic regression on retrieval statistics alone gains \sevenRetrOnly\%, comparable to tuned discounts (\sevenDisc\%), against \sevenFull\% with all features. Every other group helps, the long-range match most, but they overlap (removing any one of these three costs at most \groupLossMax{} points), and without retrieval statistics the rest falls below SSSD: \ours{} refines rather than replaces retrieval scores. \hladd{Goose's two allocators, which map a candidate's rank or child count within its source to acceptance without depth or request evidence, change $\tau$ by \gooseStaticGain\% (rank) and \gooseGain\% (count) across the five targets (Appendix~\ref{app:goose}).}

\textbf{Transfer and supervision.} Applied unchanged to the other four targets at $D\in\{8,16\}$, including Llama-3.1-8B's different tokenizer, the Qwen2.5-7B scorer changes the gain by \transferDelta{} points relative to their own fits; each target keeps its own datastore. \hladd{Tuned discounts transfer across targets as well (within \discXferMax{} points) but keep less of \ours{}-LR's gain on other workloads: fitted on chat, a median \discHEShareMed\% on HumanEval and \discCEShareMed\% on CanItEdit, against \discSBShareMed\% on Spec-Bench (Appendix~\ref{app:labels}).} On Qwen2.5-7B at these budgets, fitting on the replays of \dsEnoughGen{} ShareGPT generations (\dsEnoughLabels{}M labels) instead of \dsFullGen{} changes the gain by at most \dsTol{} points with the datastores fixed (nested subsets), and first-level labels alone come within \sOneMaxDiff{} points of the two-stage fit (Appendices~\ref{app:labels} and~\ref{app:datasize}); this measures scorer supervision, not datastore cost.

\subsection{Composing retrieval sources}
\label{sec:compose}
We test score fusion on enlarged candidate pools, not complete retrieval systems. Adding prompt lookup~\citep{saxena2023pld} and token recycling~\citep{luo2025tokenrecycling} to SSSD's candidates raises the oracle's gain on Qwen2.5-7B from \compOracleOwn\% to as much as \compOracleTrh\% (Table~\ref{tab:compose}, Appendix~\ref{app:compose}). Refitted on each pool, \ours{}-LR gains more than on SSSD's own candidates in every combination we test, reaching \compLRBest\%; on Llama-3.1-8B it rises from \llamaCompLROwn\% to \llamaCompLR\% with both sources. Native and frequency scores, extended by fixed rules that serve as controls for incompatible scales, yield up to \compWorstNative\% \emph{fewer} tokens per pass than native SSSD on its own candidates; this does not rank \ours{} against tuned fusion rules.

\subsection{Serving-engine throughput}
\label{sec:engine}
\hladd{SGLang calls SSSD's C++ tree builder with \ours{} at each step (Figure~\ref{fig:pipeline}). Fan-out and budget rules are unchanged. Each request has its own suffix automaton and statistics. In the same builder, tuned discounts (Section~\ref{sec:main}) rescale SSSD's native priorities, matching replay on every edge. On one core (medians over Spec-Bench rounds, $D=4$--$32$), building a tree takes \buildNativeR~$\mu$s natively, \buildDiscR~$\mu$s with tuned discounts, \buildLRR~$\mu$s with \ours{}-LR, and \buildGBR~$\mu$s with \ours{}-GB; the extension builds the trees of a batch in parallel. We serve Qwen2.5-7B and Llama-3.1-8B on one A100-80GB each (Appendix~\ref{app:engine-code}). On Spec-Bench, batch sizes $1$, $8$, $16$, and $32$ use SSSD's default budgets $32$, $16$, $8$, and $4$, respectively. We time every fourth turn at batch size $1$ ($140$ turns) and submit all $560$ together otherwise, alternating six methods over three runs.}

\begin{table}[t]
\centering
\small
\caption{\hladd{\textbf{In this sweep, \ours{}-LR is faster than SSSD at every load. Speedup over AR varies by batch size.} Median of three Spec-Bench runs in SGLang on one A100-80GB: autoregressive decoding (AR), speedup over AR ($\times$AR), change over SSSD ($\Delta$\%, largest in bold), and engine-counted $\tau$; tuned discounts (Section~\ref{sec:main}) run in the same C++ builder. Batch: maximum concurrency; $D$: tree budget; timings include prefill.}}
\label{tab:engine}
\begin{tabular}{@{}lrccccccccc@{}}
\toprule
 & AR & \multicolumn{2}{c}{SSSD} & \multicolumn{2}{c}{Tuned disc.} & Iso & \multicolumn{3}{c}{\ours{}-LR} & \ours{}-GB \\
\cmidrule(lr){3-4}\cmidrule(lr){5-6}\cmidrule(lr){7-7}\cmidrule(lr){8-10}\cmidrule(l){11-11}
Batch ($D$) & tok/s & $\times$AR & $\tau$ & $\Delta$\% & $\tau$ & $\Delta$\% & $\times$AR & $\Delta$\% & $\tau$ & $\Delta$\% \\
\midrule
\multicolumn{11}{@{}l}{\emph{Qwen2.5-7B}} \\
1 (32) & 74 & 1.46 & 1.98 & $+0.5$ & 1.99 & $+0.3$ & 1.48 & $\boldsymbol{+1.0}$ & 2.02 & $-0.8$ \\
8 (16) & 506 & 0.99 & 1.93 & $+1.4$ & 1.95 & $+0.1$ & 1.01 & $\boldsymbol{+2.2}$ & 1.99 & $+1.1$ \\
16 (8) & 907 & 0.93 & 1.80 & $+1.8$ & 1.83 & $+0.5$ & 0.96 & $\boldsymbol{+3.1}$ & 1.86 & $+1.3$ \\
32 (4) & 1522 & 0.83 & 1.62 & $+1.1$ & 1.63 & $-1.5$ & 0.84 & $\boldsymbol{+1.2}$ & 1.66 & $-0.5$ \\
\midrule
\multicolumn{11}{@{}l}{\emph{Llama-3.1-8B}} \\
1 (32) & 71 & 1.44 & 2.05 & $+0.5$ & 2.06 & $+0.3$ & 1.47 & $\boldsymbol{+1.9}$ & 2.12 & $-1.6$ \\
8 (16) & 469 & 1.05 & 2.01 & $+1.7$ & 2.05 & $-0.3$ & 1.07 & $\boldsymbol{+1.9}$ & 2.07 & $+0.7$ \\
16 (8) & 825 & 0.96 & 1.88 & $+1.0$ & 1.91 & $+0.3$ & 0.98 & $\boldsymbol{+2.0}$ & 1.95 & $+1.6$ \\
32 (4) & 1282 & 0.89 & 1.67 & $\boldsymbol{+0.8}$ & 1.69 & $-0.9$ & 0.89 & $+0.5$ & 1.72 & $+0.2$ \\
\bottomrule
\end{tabular}

\end{table}

\hladd{\textbf{Spec-Bench.} For Qwen2.5-7B and Llama-3.1-8B, respectively, engine $\tau$ is within \engTauAgree\% and \engLTauAgree\% of replay on the same turns. At default budgets (Table~\ref{tab:engine}), \ours{}-LR gains \engLRvsSSSD\% and \engLLRvsSSSD\% over SSSD in throughput, leading in \engPairsLRwin{} of \engPairsN{} paired runs. Tuned discounts gain \engDiscvsSSSD\% and \engLDiscvsSSSD\% at native build cost. Against discounts, \ours{}-LR changes throughput by \engLRvsDisc\% and \engLLRvsDisc\%, leading at \engAllLRaheadDisc{} of \engAllConfigs{} loads and trailing on Llama-3.1-8B at batch size $32$.}

\hladd{\textbf{Matched outputs.} Across Spec-Bench, \engMatch\% and \engLMatch\% of speculative outputs match autoregressive decoding (AR) token for token. At batch size $1$, all methods match AR in every run on \engCommonN{} of \engCommonTotal{} Qwen turns and \engLCommonN{} of \engLCommonTotal{} Llama turns. On these subsets alone, \ours{}-LR gains \engCommonLR\% and \engLCommonLR\% over SSSD. Against tuned discounts, the changes are \engCommonLRvsDisc\% for Qwen and \engLCommonLRvsDisc\% for Llama. On the full workloads, \ours{}-LR matches AR's GSM8K and RAG scores and, for Qwen, its CanItEdit pass rates (Appendix~\ref{app:engine-code}).}

\hladd{\textbf{High concurrency.} With default budgets, SSSD falls from \engSSSDbsOne$\times$ and \engLSSSDbsOne$\times$ AR throughput at batch size $1$ to \engSSSDbsMax$\times$ and \engLSSSDbsMax$\times$ at $32$. At batch size $16$, a separate sweep finds smaller default-budget gains over SSSD for both targets. There, reducing $D$ from $8$ to $4$ brings \ours{}-LR from \engBSmallSixteenDefLRvsAR$\times$ to \engBSmallSixteenFourLRvsAR$\times$ AR. At batch size $32$, AR leads at every tested budget ($D=2$--$4$, Table~\ref{tab:small-budget}). All use the full workload.}

\hladd{On CanItEdit (Appendices~\ref{app:engine-code} and~\ref{app:engine-code-llama}), where chat-tuned factors change replay $\tau$ by \ceDiscGain\%, \ours{}-LR gains \engCLRvsSSSD\% (Qwen2.5-7B) and \engKLRvsSSSD\% (Llama-3.1-8B) over SSSD and \engCLRvsDisc\% and \engKLRvsDisc\% over tuned discounts, faster than both in every run, as on HumanEval (Appendix~\ref{app:engine-humaneval}). At batch size $1$ or $8$, \ours{}-LR's gain over SSSD is \engRBudgetLRvsSSSD\% and \engBLlamaBudgetLRvsSSSD\% at every budget from $4$ to $32$, and with SSSD's adaptive draft size \engRAdaptLRvsSSSD\% and \engBLlamaAdaptLRvsSSSD\% at batch sizes $1$--$32$ (Appendices~\ref{app:engine-budget} and~\ref{app:engine-budget-more}).}

\hladd{Gains are smaller than in $\tau$ because scoring is paid in full (Table~\ref{tab:overhead}): SGLang overlaps scheduling with the forward pass only for chain drafts, so every tree-speculation step adds its CPU time. At batch size $1$, \ours{}-LR lengthens a step of \engStepMs~ms by \engStepLR\% and \ours{}-GB by \engStepGB\% (Qwen2.5-7B; \engLStepLR\% and \engLStepGB\% for Llama-3.1-8B), which offsets GB's higher acceptance in replay. A $30$-tree \ours{}-GB selected on held-out replays and served with faster tree evaluation is level with \ours{}-LR (\engTGBThirtyvsLR\%, Appendix~\ref{app:gb30}).}

\section{Related work}
\label{sec:related}
\textbf{Tree construction from acceptance estimates.} SpecInfer and SpecTr verify token trees and sets of drafts~\citep{miao2024specinfer,sun2023spectr}; Sequoia builds hardware-aware trees from positional acceptance rates~\citep{chen2024sequoia}; EAGLE-2, SpecExec, and OPT-Tree expand trees by drafter probabilities~\citep{li2024eagle2,svirschevski2024specexec,wang2025opttree}. C2T, SpecDec++, TAPS, TreeSpark, and GRAFT learn or calibrate acceptance estimates on top of a drafter's outputs~\citep{huo2025c2t,huang2024specdecpp,wang2026taps,zhou2026treespark,ye2026graft}. These estimators start from a drafter's outputs, which drafter-free proposers lack. Our contribution is not acceptance prediction itself but a retrieval-evidence formulation and controlled tests of the score properties that allocation requires; the fixed-pool experiments isolate scoring, not complete retrieval systems.

\hladd{\textbf{Drafter-free proposers.} Drafts come from prompt lookup and reference copying~\citep{saxena2023pld,yang2023llma}, adaptive n-gram tables~\citep{ou2024anpd}, multi-branch tries over prompts and past responses~\citep{zhao2024lookahead}, token recycling~\citep{luo2025tokenrecycling}, next-next-token logits as retrieval keys~\citep{liu2025logitspec}, suffix automata~\citep{hu2025samdecoding}, suffix trees~\citep{oliaro2025suffixdecoding}, $n$-grams collected by Jacobi iteration~\citep{fu2024lookahead}, datastores~\citep{he2024rest}, and their combination~\citep{marzollo2026sssd,jin2026goose,liu2026adapld}. Fixed rules already treat sources as unequally reliable: SSSD scales request-local frequencies and discounts depth, and SPECTRA serves guesses from its own $n$-gram dictionaries before external retrieval, which it measures to be accepted less often~\citep{le2025spectra}. Goose shapes the tree by source, a deep chain of context matches with wide branches of other candidates, and in an appendix variant allocates best-first by products along paths of per-source acceptance rates by rank, or of an instance-based map from adjacency counts and match length~\citep{jin2026goose}. UniSpec scores cached $n$-grams by the target's probabilities from earlier passes and sizes the tree per device~\citep{do2026unispec}. \ours{} keeps the proposer's candidates and allocator and contributes acceptance estimates from retrieval and request-local evidence, labeled by replay and conditioned on the parent's acceptance, with controlled tests on SSSD of the score properties that allocation uses (Goose's variants on SSSD's candidates: Appendix~\ref{app:goose}). Unlike a discount rule tuned to one metric and workload---which transfers across targets within \discXferMax{} points but keeps little of its gain on other workloads (Appendix~\ref{app:labels})---\ours{}'s learned estimates change gain by \transferDelta{} points across targets and, fitted on chat, carry to code.}

\textbf{Calibration.} Platt scaling and isotonic regression map scores to probabilities~\citep{platt1999probabilistic,zadrozny2002transforming,niculescu2005predicting}, and modern networks are often miscalibrated~\citep{guo2017calibration}. Our use is decision-theoretic, like calibrating predictions to the decisions they serve~\citep{zhao2021calibrating}: allocation compares path products and is invariant exactly to power maps of edge scores (Theorem~\ref{thm:power}).

\section{Conclusion}
\label{sec:conclusion}
\hladd{Sibling rankings alone cannot determine a good draft tree. Among continuous, strictly increasing maps, only power maps preserve best-first allocation over all candidate trees, and errors in conditional acceptance probabilities bound allocation loss. The 29-parameter \ours{}-LR fitted on target replays uses source and depth to estimate acceptance without a drafter or target fine-tuning. It improves allocation on SSSD's candidates across five targets (1.5B--32B) and three workloads. One scorer transfers across targets (\transferDelta{} points) and from chat to code, where tuned discounts retain only a fraction of its gain. Serving gains over SSSD are largest on code editing. The analysis extends to draft models that allocate by products of edge scores.}

\hladd{\textbf{Limitations.} \ours{} allocates only retrieved candidates. The loss bound depends on probability errors and gives no statistical guarantee for the estimator. We study fixed-budget greedy allocation and leave sampling, latency-optimal budgets and comparisons of complete retrieval systems open. Serving tests cover one GPU type, one proposer family and two targets under offline loads. On Spec-Bench, \ours{}-LR changes throughput by \engAllLRvsDisc\% versus tuned discounts. Equal-output timings cover only batch size $1$. At default budgets, AR leads at batch sizes $16$ and $32$ (Section~\ref{sec:engine}).}

\section*{AI use statement}
We used an LLM coding assistant to implement and modify the code; it also contributed to the theoretical analysis and proofs, the experimental design, the analysis of results, and the writing. The authors reviewed all AI-assisted work and take responsibility for its content.

\section*{Ethics statement}
This work accelerates inference without changing the target's decoding rule: in exact arithmetic, greedy verification emits the target's own tokens, and finite-precision engine outputs can differ as quantified in Section~\ref{sec:engine}. It trains no new language model, involves no human subjects, and uses only public models and datasets (Section~\ref{sec:setup}). Cheaper inference lowers the cost of deploying language models, with the benefits and risks of the models themselves.

\section*{Reproducibility statement}
All experiments use public models (Qwen2.5-1.5B/7B-Instruct, Llama-3.1-8B-Instruct, Qwen3-8B/32B) and public data (Spec-Bench, HumanEval, CanItEdit, and the cleaned ShareGPT split), with greedy decoding and fixed seeds for pool sampling, negative subsampling, and gradient boosting. Section~\ref{sec:setup} and Appendices~\ref{app:features}--\ref{app:calibration} specify the retrieval parameters, features, label collection, and evaluation protocol. The supplementary material contains the replay engine (suffix-array datastore, prompt trie, suffix automaton, all scores), the fitting and analysis scripts that produce every number, table, and figure from stored replay outputs and check every per-target claim, the modified C++ tree builder with a patch against SSSD, and the SGLang benchmark harness; we will release it publicly.

\bibliography{refs}
\bibliographystyle{iclr2027_conference}

\appendix
\section{Proofs}
\label{app:proofs}
\emph{Conventions.} If a parent has probability zero, $p_e$ is undefined and can be set to any value in $(0,1]$ without changing $P(u)=0$. Ties are broken by a fixed order that prefers shallower nodes.

\textbf{Lemma~\ref{lem:bestfirst}.} Every factor lies in $(0,1]$, so $\hP$ does not increase from a parent to a child. With ties broken toward shallower nodes, a parent precedes each of its children in the order, hence any prefix of the order is ancestor-closed. The first $K$ non-root nodes (all, if fewer) maximize $\sum_{u\in\cT}\hP(u)$ over all sets of at most $K$ non-root nodes, in particular over feasible trees. Best-first expansion inserts, at every step, the largest-$\hP$ node whose parent is already in the tree; by the same monotonicity this is the largest remaining node overall. \hfill$\square$

\textbf{Theorem~\ref{thm:power}.} \emph{If.} For $g(p)=p^{\alpha}$, the transformed priority is $\prod_e\hp_e^{\alpha}=\hP(u)^{\alpha}$, a strictly increasing function of $\hP(u)$, so the order of all nodes, and by Lemma~\ref{lem:bestfirst} the allocation, is unchanged.
\emph{Only if.} Consider the candidate tree with root children $a$ and $c$, where $a$ has one child $b$, and scores $\hp_a=x$, $\hp_b=y$, $\hp_c=z$ with $x,y\in(0,1]$ and $z<x$; let $K=2$. Best-first first selects $a$; it then selects $b$ if $xy>z$ and $c$ if $xy<z$. Invariance requires $g(x)g(y)>g(z)$ whenever $z<xy$ and $g(x)g(y)\le g(z)$ whenever $xy<z<x$ (a tie goes to the shallower $c$). Letting $z\uparrow xy$ and $z\downarrow xy$ (possible when $y<1$) and using continuity gives $g(xy)=g(x)g(y)$ for all $x\in(0,1]$ and $y\in(0,1)$; continuity extends this to $y=1$, which also gives $g(1)=1$. Strict monotonicity makes $g$ positive on $(0,1]$. Define $G(t)=-\log g(e^{-t})$ for $t\ge0$; then $G$ is continuous and additive, $G(s+t)=G(s)+G(t)$, hence $G(t)=\alpha t$~\citep{aczel1966lectures}, and $\alpha>0$ because $g$ is strictly increasing. Therefore $g(p)=p^{\alpha}$. \hfill$\square$

\textbf{Corollary~\ref{cor:depth}.} Expand $\log\sigma(b+a\log q)=b+a\log q-\log(1+e^{b}q^{a})$ and sum along the path. \hfill$\square$

\textbf{Corollary~\ref{cor:fusion}.} Ranking by products of $\psi_s(r_e)=\psi_s(f_s^{-1}(p_e))$ is ranking by products of $g_s(p_e)$ with $g_s=\psi_s\circ f_s^{-1}$, which is continuous and strictly increasing on $(0,1)$. \emph{If.} For $g_s(p)=p^{\alpha}$, every node is ranked by $P(u)^{\alpha}$, hence as by $P$, and best-first allocation by $P$ is optimal (Lemma~\ref{lem:bestfirst}). \emph{Only if.} Take the candidate tree of the proof of Theorem~\ref{thm:power} with all three edges from source $s$ and true probabilities $p_a=x\le\frac12$, $p_b=y<1$, and $p_c=z<x$; the root's children are feasible because $x+z<1$. With $K=2$, the optimal tree contains $b$ if $xy>z$ and $c$ if $xy<z$, so the argument of that proof gives $g_s(xy)=g_s(x)g_s(y)$ for all $x\in(0,\frac12]$ and $y\in(0,1)$. With $G(t)=-\log g_s(e^{-t})$, this reads $G(a+t)=G(a)+G(t)$ for $a\ge\log2$ and $t>0$. Expanding $G(a+t+u)$ once as $G(a)+G(t+u)$ and once as $G(a+t)+G(u)=G(a)+G(t)+G(u)$ shows that $G$ is additive on $(0,\infty)$; being continuous, $G(t)=\alpha_s t$ with $\alpha_s>0$~\citep{aczel1966lectures}, i.e., $g_s(p)=p^{\alpha_s}$ and $\psi_s=f_s^{\alpha_s}$. Finally, let $K=1$ and let the root have two children, from sources $s$ and $t$, with true probabilities $x,z\le\frac12$. Whatever the tie rule, optimality requires $x^{\alpha_s}\ge z^{\alpha_t}$ whenever $x>z$ and $x^{\alpha_s}\le z^{\alpha_t}$ whenever $x<z$; letting $z\to x$ gives $x^{\alpha_s}=x^{\alpha_t}$ for all $x\in(0,\frac12)$, hence $\alpha_s=\alpha_t$. \hfill$\square$

\textbf{Proposition~\ref{prop:rankpoor}.} Let the root have children $c_1,b_1,\dots,b_{K-1}$ and let $c_1\to c_2\to\dots\to c_K$ be a chain. Set the true probabilities $p_{c_d}=1-\eta$ and $p_{b_j}=\delta$ with $(K-1)\delta\le\eta$, so that the root's children, of which at most one is accepted, have total probability at most one, and the score $\hp_{c_d}=0.5$, $\hp_{b_j}=0.4$. Every parent other than the root has a single child, and at the root the score orders $c_1$ above every $b_j$, as the truth does, so every set of siblings is ordered correctly. Best-first selects $c_1$ ($0.5$) and then the $b_j$ ($0.4>0.25=\hP(c_2)$), giving $E(\widehat\cT)=(1-\eta)+(K-1)\delta$. The chain $c_{1:K}$ gives $E(\cT^\star)\ge\sum_{d=1}^{K}(1-\eta)^d\ge K(1-\eta)^K$. Choosing $\eta$ small enough, and $\delta\le\eta/(K-1)$, makes the ratio at most $(1+\varepsilon)/K$. \hfill$\square$

\textbf{Proposition~\ref{prop:regret}.} By Theorem~\ref{thm:power}, $\widehat\cT$ is also the best-first tree under the scores $\hp_e^{\alpha}$, whose path products are $\hP(u)^{\alpha}$, so it suffices to prove the case $\alpha=1$. Write $E(\cT^\star)-E(\widehat\cT)=[E(\cT^\star)-\widehat E(\cT^\star)]+[\widehat E(\cT^\star)-\widehat E(\widehat\cT)]+[\widehat E(\widehat\cT)-E(\widehat\cT)]$. The middle term is non-positive by optimality of $\widehat\cT$ for $\widehat E$ (Lemma~\ref{lem:bestfirst}). In the outer terms, nodes in $\cT^\star\cap\widehat\cT$ cancel, leaving at most $\sum_{u\in\cT^\star\triangle\widehat\cT}|\hP(u)-P(u)|$. For the second inequality, telescope $\prod_{i=1}^{d}a_i-\prod_{i=1}^{d}b_i=\sum_{i=1}^{d}\big(\prod_{j<i}a_j\big)(a_i-b_i)\big(\prod_{j>i}b_j\big)$ and bound every product by one. \hfill$\square$

\section{Evidence features}
\label{app:features}
Every feature of an edge $e$ from parent $v$ to token $x$ at depth $d$ is computed from the proposer's retrieval results and the request's verified prefix $h$; the drafted path $\pi$ is the root path of $v$. Absent sources contribute zeros and a zero indicator.

\begin{center}
\small
\begin{tabular}{@{}>{\raggedright\arraybackslash}p{0.25\linewidth}>{\raggedright\arraybackslash}p{0.71\linewidth}@{}}
\toprule
Group & Features \\
\midrule
Retrieval (prompt/output trie) & indicator; $\log q$ and $\log(1+Z)$ of the matched order with the largest $q$ (ties to the longer order); the longest matched order; the number of matched orders proposing $x$ \\
Retrieval (datastore) & indicator; $\log q$; $\log(1+Z)$; matched suffix length after back-off \\
Retrieval (prompt lookup) & indicator; matched $n$-gram length; position in the copied chain \\
Retrieval (token recycling) & indicator; rank of $x$ in the recycled top-$k$ list; recycled log-probability \\
Retrieval (shared) & depth $d$; number of sources proposing $x$ \\
Request context & $\log(1+c)$ with $c$ the occurrences of $x$ in $h\pi$; indicator that $x$ never occurs; $\log(1+r)$ with $r$ the distance from the last occurrence \\
Long-range match & indicator $L_e<0$ ($x$ never follows any earlier suffix); $\log(1+L_e)$; $\log(1+\ell_e)$; indicator $L_e=\ell_e\ge1$; $\log(1+\ell_e-L_e)$; $\log$ of the number of distinct successors of the matched state \\
Sibling structure & entropy of the child counts at $v$ in the trie and in the datastore \\
\bottomrule
\end{tabular}
\end{center}

The suffix automaton is built online over $h$ (amortized $O(1)$ per token) and walked along $\pi$; $\ell_e$ is the length of the longest suffix of $h\pi$ that occurs in $h$ ending before its last position, and $L_e$ the length of the longest suffix of $h\pi$ that occurs in $h$ followed by $x$ ($-1$ if $x$ does not occur in $h$). When $L_e=-1$, the features $\log(1+L_e)$, $\log(1+\ell_e-L_e)$, and the indicator $L_e=\ell_e\ge1$ are set to zero; when $x$ never occurs in $h\pi$, so is $\log(1+r)$. Algorithm~\ref{alg:caltree} shows where the features enter one decoding step.

\begin{algorithm}[h]
\caption{\textbf{\ours{} inside a drafter-free proposer, one decoding step.} Lines~3 and~8 replace the proposer's edge scores; everything else is the proposer's own.}
\label{alg:caltree}
\small
\begin{algorithmic}[1]
\Require verified prefix $h$; budget $K$; retrieval sources; fitted edge model $\hp$ (\ours{}-LR: $\hp_e=\sigma(w^\top\phi_e+b)$)
\State $\cC\gets$ candidates retrieved for $h$ from every source, merged into one tree \Comment{unchanged}
\State $\cT\gets\{\mathrm{root}\}$;\quad $\mathcal{F}\gets$ children of the root in $\cC$
\State $\hP(v)\gets\hp(\phi_e)$ for every $v\in\mathcal{F}$, with $e$ the edge into $v$ \Comment{evidence, Section~\ref{sec:method}}
\While{$|\cT\setminus\{\mathrm{root}\}|<K$ and $\mathcal{F}\neq\emptyset$}
  \State $u\gets\arg\max_{v\in\mathcal{F}}\hP(v)$ \Comment{best-first (Lemma~\ref{lem:bestfirst})}
  \State $\cT\gets\cT\cup\{u\}$;\quad $\mathcal{F}\gets\mathcal{F}\setminus\{u\}$
  \For{every child $c$ of $u$ in $\cC$, with $e$ the edge into $c$}
    \State $\hP(c)\gets\hP(u)\,\hp(\phi_e)$;\quad $\mathcal{F}\gets\mathcal{F}\cup\{c\}$ \Comment{$\phi_e$ extends $u$'s automaton walk}
  \EndFor
\EndWhile
\State \Return $\cT$ \Comment{verified in one forward pass of the target}
\end{algorithmic}
\end{algorithm}

\section{Replay protocol}
\label{app:replay}
The $2048$ ShareGPT prompts of each datastore are sampled from $52{,}934$ deduplicated English first turns after removing every prompt that shares more than half of its word $5$-grams with an evaluation turn (the largest remaining overlap is $0.25$). The request-local trie is queried with every suffix of length $\le4$ of the verified prefix, so a $k$-token match continues for up to $8-k$ tokens, and the datastore with the length-$4$ suffix. SSSD's rule sets the datastore continuation length and the per-node fan-out from the budget: $(3,3)$, $(5,5)$, $(6,5)$, and $(6,5)$ for $D=4,8,16,32$. Native SSSD scores a node by the product of frequency ratios along its path, multiplying request-local edges by $0.6+0.1k$ for a $k$-token match, and takes the maximum over the sources and matched orders that propose it; Frequency and Iso instead take, at each edge, the largest ratio or source-wise map over sources, and Iso falls back to its depth-$1$ map where a depth group has fewer than $200$ labels. Each Spec-Bench turn is replayed against its stored greedy trace. A round builds a draft tree from the verified prefix with the method under test, verifies it greedily against the trace (the longest root path that agrees with the trace is accepted and the next trace token is emitted), and appends the emitted tokens to the prefix, the request-local trie, the suffix automaton, and the recycling table. Because every method emits the trace, the per-turn outputs of all methods are identical and are checked to be; methods differ only in the number of rounds. Prompt lookup~\citep{saxena2023pld} proposes the continuation after the most recent earlier match of the longest suffix of length $\le8$, chained up to $8$ tokens; token recycling~\citep{luo2025tokenrecycling} proposes the top-$8$ successors of the parent token in the target's own next-token distributions earlier in the request, and its \emph{warm} variant initializes this table from the target's distributions over its datastore generations; after each round, the table is updated only with the distributions at the newly accepted positions, all of which that round's verification pass has computed. The datastore is a suffix array over the $2048$ ShareGPT completions of the same target, sampled as in SSSD's C++ reader (evenly spaced over the matching range, at most $100$ continuations of at most the continuation length, back-off while fewer than $50$ continuations match); we verified the sampling against a brute-force implementation of the same rule on $150$ random datastores and queries, and the request-local index against a transcription of SSSD's C++ insertion rules (prompt windows start at every position but the last three, which join the output buffer; output windows are inserted once $8$ tokens are available) on random sequences. Finally, we run SSSD's C++ extension (with our C++ implementation of \ours{}) and our replay side by side on the first $20$ Spec-Bench turns, feeding both the same verified prefixes. With \ours{}-LR, over \cppRounds{} rounds at $D\in\{8,16,32\}$, \cppRetrievalEqual{} groups of retrieved candidates coincide and every feature and edge probability agrees to within \cppMaxDelta{}; the same holds for Iso, while \ours{}-GB's probabilities differ on \cppGBDiff\% of edges, whose features lie within rounding error of a split threshold. With LR and Iso, trees differ only where candidates have exactly equal scores and are expanded in a different order. Because native SSSD breaks such ties by the layout of its hash tables, which changes even between runs of the extension, we also replay all $560$ turns of Qwen2.5-7B through the extension itself: $\tau$ differs from our replay by at most \cppTauLR\% for \ours{}-LR and \cppTauNative\% for native SSSD, where our insertion-order tie-breaking favors the baseline slightly.

\section{Training labels}
\label{app:labels}
For each target, $256$ held-out ShareGPT generations per fold are replayed against a datastore built from the other fold's $1024$ completions, with $D=16$ for stage~2. Table~\ref{tab:labels} lists the resulting labels (stage-1 negatives are subsampled at rate $1/4$ and carry weight $4$) and the calibration of a model fitted on one fold and evaluated on the other: weighted log-loss for both folds and, at each depth $d$, the larger of the two folds' absolute mean errors $|b_d|$ of the predicted probability.

\textbf{Fitting.} \ours{}-LR takes weighted Newton steps with a ridge penalty of $10^{-3}$ on the weighted sum of log-likelihood terms, applied to every weight but the bias, on unstandardized features, for at most $60$ iterations, stopping once no coordinate moves by more than $10^{-8}$. Each fold's stage-2 trees are built with a stage-1 model fitted on that fold's own stage-1 labels; the final model uses the labels of both folds. \ours{}-GB uses scikit-learn's histogram gradient boosting~\citep{pedregosa2011scikit} (version 1.8) with $300$ iterations, learning rate $0.08$, $31$ leaves per tree, and $\ell_2$ regularization $1$ on the same labels and weights; the library's default early-stopping check on a $10\%$ validation split never triggered. Iso fits weighted isotonic regressions of each source's native statistic per source and depth group on the same labels.

On Qwen2.5-7B, stage~2 matters for Iso but hardly for \ours{}-LR. Fitted on the stage-1 labels alone, which contain first-level candidates only, \ours{}-LR gains \sOneLR\% on Qwen2.5-7B at $D\in\{4,8,16,32\}$, within \sOneMaxDiff{} points of the two-stage fit (\sTwoLR\%) at every budget, and stays calibrated at depths $2$ to $\ge4$ (expected calibration error at most \sOneEce{} on Spec-Bench, $D=16$): its evidence extends to depths absent from its labels. Iso, which sees only frequency ratios, must then apply its depth-$1$ maps at every depth and loses up to \sOneIsoDrop{} points.

\begin{table}[h]
\centering
\small
\caption{Self-supervised labels per target (SSSD candidates) and cross-fold calibration of \ours{}-LR (log-loss for both folds; $|b_d|$: the larger of the two).}
\label{tab:labels}
\begin{tabular}{@{}lrrrccccc@{}}
\toprule
Target & Labels & Positive & Stage 2 & Log-loss (folds) & $|b_1|$ & $|b_2|$ & $|b_3|$ & $|b_{\ge4}|$ \\
\midrule
Qwen2.5-7B & 3.68M & 310k & 813k & 0.0639/0.0656 & 0.000 & 0.008 & 0.016 & 0.014 \\
Llama-3.1-8B & 3.46M & 301k & 743k & 0.0612/0.0627 & 0.000 & 0.012 & 0.021 & 0.026 \\
Qwen3-8B & 4.70M & 381k & 1042k & 0.0626/0.0632 & 0.000 & 0.004 & 0.017 & 0.012 \\
Qwen3-32B & 4.64M & 351k & 1057k & 0.0620/0.0628 & 0.000 & 0.006 & 0.013 & 0.022 \\
Qwen2.5-1.5B & 2.78M & 302k & 587k & 0.0622/0.0610 & 0.000 & 0.012 & 0.017 & 0.013 \\
\bottomrule
\end{tabular}

\end{table}

\textbf{Tuned discounts.} This control multiplies each native path priority (Appendix~\ref{app:replay}) of a candidate at depth $d$ from source $s$ (request-local or datastore) by $\prod_{j\le d}c_{s,\min(j,4)}$ and keeps the maximum over sources and matched orders, so that $c\equiv1$ reproduces native SSSD exactly. Scaling both depth-$1$ factors by a common constant changes no order, so the request-local one is fixed to $1$. For each target, the other seven factors are chosen by coordinate ascent over $\{0.1,0.2,0.3,0.5,0.7,1,1.4,2,3\}$ (two sweeps from $c\equiv1$; a factor changes only if that saves passes) to maximize $\tau$ at $D=16$ on the replays that supply the labels above. Starting from these factors, a pattern search then refines them separately at each budget on a continuous scale: each round tries multiplying and dividing every factor by $1.4$, later by $1.15$, and keeps the best move if it saves passes (at most two moves per step size, searched on each fold's first $128$ generations). Each budget uses its own refined factors (Table~\ref{tab:discounts}), an advantage that \ours{}'s single model does not have. On the tuning replays (each fold's first $256$ generations) they raise $\tau$ by \discTrain\%, within \discTransfer{} points of their Spec-Bench gains; the refinement moves the Spec-Bench gains of the $D=16$ coordinate-ascent factors used at every budget from \discCoordRange\% to \discRange\%. The search still does not establish the best factors of this family. The factors set search priorities rather than probabilities; with factors above one, priorities can grow along a path, so Lemma~\ref{lem:bestfirst} does not apply to this control.

\hladd{\textbf{Transfer of the discounts.} Applied unchanged to the other four targets at $D\in\{8,16\}$, Qwen2.5-7B's refined factors change their Spec-Bench gains by at most \discXferMax{} points relative to each target's own factors, much as \ours{}-LR's scorer does (\transferDelta{}). They keep less across workloads: fitted on ShareGPT, the discounts gain \discHEGain\% on HumanEval and \discCEGain\% on CanItEdit at $D=4$--$32$, against \discSBGain\% on Spec-Bench. This is a median \discHEShareMed\% and \discCEShareMed\% of \ours{}-LR's gain, against \discSBShareMed\% on Spec-Bench, and they fall below SSSD in \discHEBelowZero{} and \discCEBelowZero{} of the $20$ settings (Appendix~\ref{app:humaneval}).}

\begin{table}[h]
\centering
\small
\caption{\textbf{Discounts tuned for $\tau$ at each budget.} Factors per source and depth group (request-local depth-$1$ factor fixed to $1$) refined at each budget $D$ on the label replays, and gains in $\tau$ (\%) over native SSSD at the same $D$ on those replays (Tuning) and on Spec-Bench, with \ours{}-LR's Spec-Bench gain for reference.}
\label{tab:discounts}
\setlength{\tabcolsep}{3.6pt}
\begin{tabular}{@{}lrccccccccrr@{}}
\toprule
 & & \multicolumn{3}{c}{Request-local} & \multicolumn{4}{c}{Datastore} & \multicolumn{3}{c}{Gain in $\tau$ (\%)} \\
\cmidrule(lr){3-5}\cmidrule(lr){6-9}\cmidrule(l){10-12}
Target & $D$ & $d{=}2$ & $d{=}3$ & $d{\ge}4$ & $d{=}1$ & $d{=}2$ & $d{=}3$ & $d{\ge}4$ & Tuning & Spec-Bench & \ours{}-LR \\
\midrule
Qwen2.5-7B & 4 & 1.00 & 0.50 & 1.00 & 0.80 & 0.45 & 0.70 & 0.70 & $+0.9$ & $+0.7$ & $+2.9$ \\
 & 8 & 1.00 & 0.50 & 1.00 & 0.98 & 0.24 & 0.70 & 0.61 & $+1.4$ & $+1.3$ & $+3.8$ \\
 & 16 & 1.00 & 0.57 & 1.00 & 0.80 & 0.20 & 0.70 & 0.70 & $+1.6$ & $+1.6$ & $+3.3$ \\
 & 32 & 1.00 & 0.50 & 1.00 & 0.70 & 0.20 & 0.61 & 0.80 & $+1.1$ & $+1.2$ & $+2.6$ \\
\midrule
Llama-3.1-8B & 4 & 1.40 & 0.48 & 1.00 & 0.50 & 0.32 & 0.70 & 0.70 & $+0.8$ & $+1.1$ & $+2.9$ \\
 & 8 & 1.40 & 0.30 & 1.00 & 0.50 & 0.45 & 0.70 & 0.70 & $+1.5$ & $+1.4$ & $+4.1$ \\
 & 16 & 1.40 & 0.30 & 1.00 & 0.80 & 0.14 & 0.61 & 0.70 & $+1.8$ & $+1.7$ & $+3.4$ \\
 & 32 & 1.40 & 0.34 & 1.15 & 0.36 & 0.20 & 0.70 & 0.70 & $+1.2$ & $+1.2$ & $+2.6$ \\
\midrule
Qwen3-8B & 4 & 0.98 & 0.70 & 1.00 & 0.80 & 0.48 & 0.70 & 0.70 & $+0.8$ & $+0.8$ & $+3.0$ \\
 & 8 & 0.70 & 0.80 & 0.87 & 0.70 & 0.42 & 0.98 & 0.70 & $+1.4$ & $+1.2$ & $+3.8$ \\
 & 16 & 0.70 & 0.50 & 1.00 & 0.70 & 0.30 & 0.61 & 0.70 & $+1.4$ & $+1.3$ & $+3.5$ \\
 & 32 & 0.98 & 0.80 & 1.00 & 0.70 & 0.21 & 0.70 & 0.70 & $+1.1$ & $+1.1$ & $+2.9$ \\
\midrule
Qwen3-32B & 4 & 1.15 & 0.70 & 1.00 & 1.00 & 0.42 & 1.13 & 0.70 & $+0.8$ & $+0.7$ & $+2.8$ \\
 & 8 & 1.00 & 0.80 & 0.71 & 1.00 & 0.48 & 0.70 & 0.70 & $+1.4$ & $+1.4$ & $+3.8$ \\
 & 16 & 1.00 & 0.70 & 1.00 & 1.15 & 0.42 & 0.70 & 0.50 & $+1.2$ & $+1.1$ & $+3.2$ \\
 & 32 & 1.00 & 0.50 & 1.22 & 1.00 & 0.30 & 0.70 & 0.61 & $+0.9$ & $+1.0$ & $+2.7$ \\
\midrule
Qwen2.5-1.5B & 4 & 2.00 & 0.48 & 1.00 & 0.50 & 0.32 & 0.50 & 0.70 & $+1.6$ & $+1.9$ & $+4.3$ \\
 & 8 & 2.00 & 0.42 & 1.00 & 0.80 & 0.20 & 0.43 & 0.70 & $+2.0$ & $+2.1$ & $+6.5$ \\
 & 16 & 2.00 & 0.30 & 1.00 & 0.57 & 0.17 & 0.50 & 0.70 & $+2.5$ & $+2.5$ & $+5.0$ \\
 & 32 & 2.00 & 0.30 & 1.40 & 0.50 & 0.20 & 0.50 & 0.80 & $+1.5$ & $+1.8$ & $+3.4$ \\
\bottomrule
\end{tabular}

\end{table}

\section{Code generation and editing}
\label{app:humaneval}
HumanEval~\citep{chen2021codex} contains $164$ Python function-completion problems; the signature and docstring of each problem form the user message. CanItEdit~\citep{cassano2023canitedit} contains $105$ Python editing problems, each with a descriptive and a lazy instruction; the user message asks for the complete edited code, followed by the original code in a code block and the instruction, for $210$ requests, and bootstrap intervals resample problems. Every target generates up to $1024$ tokens greedily, as for Spec-Bench. Nothing is refitted: all scores and datastores are those fitted on and built from the ShareGPT generations (Section~\ref{sec:setup}), whose prompts share at most \heOverlap\% and \ceOverlap\% of their word $5$-grams with a HumanEval and a CanItEdit prompt. Of the output tokens, \heCopy\% on HumanEval, \ceCopy\% on CanItEdit, and \sbCopy\% on Spec-Bench lie in $8$-grams that also occur in the request's prompt, and native SSSD reaches $\tau=$\,\heTau{} on HumanEval and \ceTau{} on CanItEdit at $D=16$. Across $D\in\{4,8,16,32\}$, \ours{}-LR gains \heLR\% and \ceLR\%, and frequency products \heFreq\% and \ceFreq\%; Tables~\ref{tab:humaneval} and~\ref{tab:canitedit} detail $D\in\{8,16\}$.

\begin{table}[h]
\centering
\small
\caption{HumanEval: gain in $\tau$ over native SSSD (\%) with the scores and datastores fitted on and built from ShareGPT.}
\label{tab:humaneval}
\setlength{\tabcolsep}{4pt}
\begin{tabular}{@{}lcccccccccc@{}}
\toprule
 & \multicolumn{2}{c}{Qwen2.5-7B} & \multicolumn{2}{c}{Llama-3.1-8B} & \multicolumn{2}{c}{Qwen3-8B} & \multicolumn{2}{c}{Qwen3-32B} & \multicolumn{2}{c}{Qwen2.5-1.5B} \\
\cmidrule(lr){2-3}\cmidrule(lr){4-5}\cmidrule(lr){6-7}\cmidrule(lr){8-9}\cmidrule(lr){10-11}
Score & $D{=}8$ & $D{=}16$ & $D{=}8$ & $D{=}16$ & $D{=}8$ & $D{=}16$ & $D{=}8$ & $D{=}16$ & $D{=}8$ & $D{=}16$ \\
\midrule
Frequency product & $-2.9$ & $-2.9$ & $-2.6$ & $-2.1$ & $-2.3$ & $-1.7$ & $-1.4$ & $-2.0$ & $-2.3$ & $-2.4$ \\
Iso (source$\times$depth) & $+0.3$ & $+0.9$ & $+0.4$ & $+1.2$ & $+0.5$ & $+1.1$ & $+0.6$ & $+0.9$ & $+1.7$ & $+1.0$ \\
\ours{}-LR & $+3.6$ & $+3.7$ & $+3.7$ & $+3.7$ & $+5.1$ & $+4.2$ & $+5.7$ & $+3.7$ & $+4.5$ & $+3.9$ \\
\ours{}-GB & $+4.8$ & $+4.6$ & $+4.9$ & $+5.2$ & $+5.4$ & $+4.8$ & $+5.8$ & $+4.0$ & $+5.5$ & $+4.6$ \\
Oracle & $+33.2$ & $+22.9$ & $+33.6$ & $+23.1$ & $+33.5$ & $+23.6$ & $+33.2$ & $+22.3$ & $+34.9$ & $+23.6$ \\
\bottomrule
\end{tabular}

\end{table}

\begin{table}[h]
\centering
\small
\caption{CanItEdit: gain in $\tau$ over native SSSD (\%) with the scores and datastores fitted on and built from ShareGPT.}
\label{tab:canitedit}
\setlength{\tabcolsep}{4pt}
\begin{tabular}{@{}lcccccccccc@{}}
\toprule
 & \multicolumn{2}{c}{Qwen2.5-7B} & \multicolumn{2}{c}{Llama-3.1-8B} & \multicolumn{2}{c}{Qwen3-8B} & \multicolumn{2}{c}{Qwen3-32B} & \multicolumn{2}{c}{Qwen2.5-1.5B} \\
\cmidrule(lr){2-3}\cmidrule(lr){4-5}\cmidrule(lr){6-7}\cmidrule(lr){8-9}\cmidrule(lr){10-11}
Score & $D{=}8$ & $D{=}16$ & $D{=}8$ & $D{=}16$ & $D{=}8$ & $D{=}16$ & $D{=}8$ & $D{=}16$ & $D{=}8$ & $D{=}16$ \\
\midrule
Frequency product & $+3.7$ & $+1.9$ & $+2.4$ & $+1.4$ & $+4.3$ & $+2.6$ & $+3.1$ & $+1.7$ & $+14.6$ & $+9.5$ \\
Iso (source$\times$depth) & $-0.3$ & $+3.7$ & $+1.3$ & $+3.6$ & $-0.1$ & $+3.6$ & $-2.4$ & $+2.7$ & $+11.0$ & $+9.4$ \\
\ours{}-LR & $+12.1$ & $+8.8$ & $+10.8$ & $+7.7$ & $+12.7$ & $+8.8$ & $+10.9$ & $+8.4$ & $+24.5$ & $+15.4$ \\
\ours{}-GB & $+12.8$ & $+9.4$ & $+11.8$ & $+8.7$ & $+12.7$ & $+8.9$ & $+11.1$ & $+8.3$ & $+24.9$ & $+15.6$ \\
Oracle & $+34.2$ & $+22.4$ & $+34.4$ & $+22.4$ & $+32.6$ & $+21.1$ & $+31.5$ & $+21.1$ & $+36.9$ & $+22.2$ \\
\bottomrule
\end{tabular}

\end{table}

\section{Amount of supervision}
\label{app:datasize}
Table~\ref{tab:datasize} refits \ours{}-LR and Iso for Qwen2.5-7B on the replays of the first $n$ ShareGPT generations of each fold, with both labeling stages and all datastores unchanged, and replays Spec-Bench with the refitted scores. The subsets are nested, so the table does not measure variability across independently resampled training sets.

\begin{table}[h]
\centering
\small
\caption{Gain in $\tau$ over native SSSD (Spec-Bench, Qwen2.5-7B, \%) of scores fitted on the labels of $n$ generations per fold; $n=256$ is the main setting.}
\label{tab:datasize}
\begin{tabular}{@{}rrrcccc@{}}
\toprule
\multicolumn{3}{c}{Supervision} & \multicolumn{2}{c}{Iso} & \multicolumn{2}{c}{\ours{}-LR} \\
\cmidrule(r){1-3}\cmidrule(lr){4-5}\cmidrule(l){6-7}
Per fold & Total & Labels & $D{=}8$ & $D{=}16$ & $D{=}8$ & $D{=}16$ \\
\midrule
2 & 4 & 0.03M & $+0.6$ & $+1.0$ & $+3.5$ & $+3.2$ \\
4 & 8 & 0.06M & $+0.4$ & $+0.9$ & $+3.6$ & $+3.2$ \\
8 & 16 & 0.11M & $+0.7$ & $+1.0$ & $+3.8$ & $+3.4$ \\
16 & 32 & 0.20M & $+0.7$ & $+1.0$ & $+3.8$ & $+3.3$ \\
32 & 64 & 0.45M & $+0.7$ & $+1.1$ & $+3.8$ & $+3.3$ \\
64 & 128 & 0.94M & $+0.8$ & $+1.1$ & $+3.8$ & $+3.3$ \\
128 & 256 & 1.83M & $+0.9$ & $+1.1$ & $+3.8$ & $+3.3$ \\
256 & 512 & 3.68M & $+0.8$ & $+1.1$ & $+3.8$ & $+3.3$ \\
\bottomrule
\end{tabular}

\end{table}

\section{Spec-Bench gains by budget and category}
\label{app:categories}
Table~\ref{tab:specbench} lists the gains of Figure~\ref{fig:budget} with native SSSD's $\tau$, and Table~\ref{tab:categories} breaks those of \ours{}-LR down by Spec-Bench category; MT-Bench covers both turns of its $80$ questions, the second conditioned on the target's own first answer.
\begin{table}[h]
\centering
\small
\caption{Spec-Bench: native SSSD's $\tau$ and gains in $\tau$ (\%) over it with retrieval fixed at each prefix and budget, per target and budget (Figure~\ref{fig:budget}); bold: best non-oracle score per row. Tuned: discounts tuned for $\tau$ at each budget (Appendix~\ref{app:labels}).}
\label{tab:specbench}
\begin{tabular}{@{}lrcrrrrrr@{}}
\toprule
Target & $D$ & Native $\tau$ & Freq. & Tuned & Iso & LR & GB & Oracle \\
\midrule
Qwen2.5-7B & 4 & 1.61 & $-0.5$ & $+0.7$ & $+0.3$ & $+2.9$ & $\boldsymbol{+3.8}$ & $+32.1$ \\
 & 8 & 1.80 & $-2.9$ & $+1.3$ & $+0.8$ & $+3.8$ & $\boldsymbol{+5.0}$ & $+27.5$ \\
 & 16 & 1.92 & $-2.1$ & $+1.6$ & $+1.1$ & $+3.3$ & $\boldsymbol{+4.4}$ & $+19.3$ \\
 & 32 & 1.99 & $-0.7$ & $+1.2$ & $+0.8$ & $+2.6$ & $\boldsymbol{+3.4}$ & $+15.0$ \\
\midrule
Llama-3.1-8B & 4 & 1.67 & $-0.2$ & $+1.1$ & $+0.5$ & $+2.9$ & $\boldsymbol{+3.9}$ & $+29.6$ \\
 & 8 & 1.89 & $-2.3$ & $+1.4$ & $+0.9$ & $+4.1$ & $\boldsymbol{+5.3}$ & $+26.3$ \\
 & 16 & 2.02 & $-1.6$ & $+1.7$ & $+1.2$ & $+3.4$ & $\boldsymbol{+4.7}$ & $+18.2$ \\
 & 32 & 2.10 & $-0.4$ & $+1.2$ & $+0.8$ & $+2.6$ & $\boldsymbol{+3.4}$ & $+13.9$ \\
\midrule
Qwen3-8B & 4 & 1.57 & $-0.7$ & $+0.8$ & $+0.5$ & $+3.0$ & $\boldsymbol{+3.5}$ & $+32.4$ \\
 & 8 & 1.75 & $-3.3$ & $+1.2$ & $+0.5$ & $+3.8$ & $\boldsymbol{+4.6}$ & $+27.1$ \\
 & 16 & 1.87 & $-2.4$ & $+1.3$ & $+0.7$ & $+3.5$ & $\boldsymbol{+4.2}$ & $+19.5$ \\
 & 32 & 1.93 & $-0.9$ & $+1.1$ & $+0.7$ & $+2.9$ & $\boldsymbol{+3.3}$ & $+15.5$ \\
\midrule
Qwen3-32B & 4 & 1.51 & $-0.9$ & $+0.7$ & $+0.4$ & $+2.8$ & $\boldsymbol{+3.5}$ & $+32.2$ \\
 & 8 & 1.66 & $-3.5$ & $+1.4$ & $+0.8$ & $+3.8$ & $\boldsymbol{+4.7}$ & $+26.3$ \\
 & 16 & 1.76 & $-2.7$ & $+1.1$ & $+0.7$ & $+3.2$ & $\boldsymbol{+4.0}$ & $+19.0$ \\
 & 32 & 1.82 & $-1.1$ & $+1.0$ & $+0.6$ & $+2.7$ & $\boldsymbol{+3.2}$ & $+15.5$ \\
\midrule
Qwen2.5-1.5B & 4 & 1.95 & $+0.7$ & $+1.9$ & $+1.7$ & $+4.3$ & $\boldsymbol{+5.0}$ & $+30.3$ \\
 & 8 & 2.31 & $-0.2$ & $+2.1$ & $+2.6$ & $+6.5$ & $\boldsymbol{+7.2}$ & $+30.9$ \\
 & 16 & 2.51 & $-0.3$ & $+2.5$ & $+2.3$ & $+5.0$ & $\boldsymbol{+5.9}$ & $+20.6$ \\
 & 32 & 2.64 & $+0.1$ & $+1.8$ & $+1.5$ & $+3.4$ & $\boldsymbol{+4.1}$ & $+14.7$ \\
\bottomrule
\end{tabular}

\end{table}
\begin{table}[h]
\centering
\small
\caption{Gain in $\tau$ of \ours{}-LR over native SSSD by Spec-Bench category ($D=16$, \%).}
\label{tab:categories}
\begin{tabular}{@{}lccccccc@{}}
\toprule
Target & MT & Trans. & Summ. & QA & Math & RAG & All \\
\midrule
Qwen2.5-7B & $+3.5$ & $+2.3$ & $+3.1$ & $+2.7$ & $+3.0$ & $+4.0$ & $+3.3$ \\
Llama-3.1-8B & $+3.8$ & $+0.8$ & $+2.9$ & $+2.6$ & $+3.4$ & $+5.1$ & $+3.4$ \\
Qwen3-8B & $+3.9$ & $+1.9$ & $+2.6$ & $+2.9$ & $+2.9$ & $+4.4$ & $+3.5$ \\
Qwen3-32B & $+3.6$ & $+0.8$ & $+2.5$ & $+2.8$ & $+2.1$ & $+4.1$ & $+3.2$ \\
Qwen2.5-1.5B & $+4.8$ & $+2.7$ & $+7.1$ & $+4.3$ & $+3.9$ & $+6.9$ & $+5.0$ \\
\bottomrule
\end{tabular}

\end{table}

\section{Accepted lengths}
\label{app:lengths}
\begin{figure}[h]
\centering
\includegraphics[width=\linewidth]{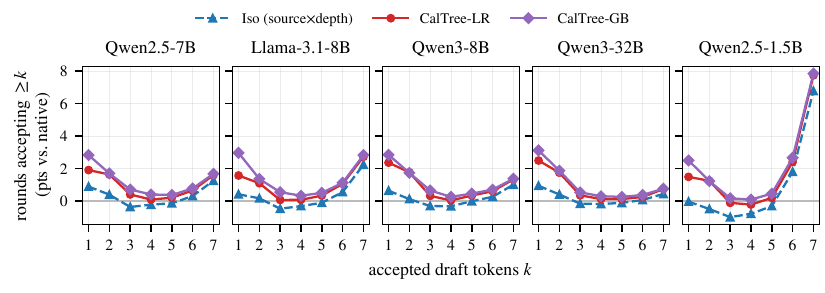}
\caption{Change in the share of verification rounds that accept at least $k$ draft tokens, relative to native SSSD with retrieval fixed at each prefix and budget (Spec-Bench, $D=16$, percentage points).}
\label{fig:lengths}
\end{figure}

Figure~\ref{fig:lengths} decomposes the gains of Section~\ref{sec:main} by the number of draft tokens accepted per round. At $D=16$, drafts are at most \lenMaxDepth{} tokens deep: request-local windows hold $8$ tokens, so a match of one token continues for at most $7$, and SSSD's rule continues datastore matches for at most $6$; full-depth runs thus copy the request's own text. The feature ablations of Table~\ref{tab:ablation} separate the two ends on Qwen2.5-7B. With retrieval statistics alone, \ours{}-LR keeps most of its full-depth gain (\lenRetrTop{} instead of \lenSevenTop{} points), as does the model without the long-range match (\lenNoSamTop{} points), but its gain at the first position falls from \lenSevenFirst{} to \lenRetrFirst{} points.

\section{Calibration by target and depth}
\label{app:calibration}
Table~\ref{tab:calibration} reports, for every target, the expected calibration error ($20$ equal-width bins) of the edges each score placed in its trees and the verifier compared at $D=16$, and the mean predicted versus observed acceptance of these edges by depth. SSSD's native priorities are path scores rather than probabilities and are omitted. Each score is evaluated on its own compared edges, so the populations differ between scores; these are calibration diagnostics, not estimates of the pointwise errors in Proposition~\ref{prop:regret}. Table~\ref{tab:transforms} lists every tested transform of the Qwen2.5-7B scores behind Table~\ref{tab:ablation}.

\hladd{\textbf{Path products on common prefixes.} The chain rule~\eqref{eq:chain} needs every factor to condition on the same request and on the parent path being matched, and an edge-wise check on each score's own trees does not test that the products are right. We therefore fix the prefixes and the paths: at every \pathStride{}th position of all \pathTurns{} Spec-Bench turns of Qwen2.5-7B (\pathPrefixes{} prefixes), SSSD's candidate tree is expanded completely to depth \pathDepth{} without any score, giving \pathMillions{}M paths that are the same for every score. Each path is scored by the product of a score's edge probabilities (SSSD: its native path score) and labeled by whether the whole path equals the target's greedy continuation. Table~\ref{tab:paths} reports the observed match rate divided by the mean predicted path probability. \ours{}-LR's products are close at shallow depths and grow optimistic with depth on the paths that an allocator can select (\pathLRhigh{}), as its small conditional errors compound; \ours{}-GB stays at or above \pathGBhighMin{}, while native SSSD scores overstate these paths (\pathNativeHigh{}). Depth exponents that shrink deep probabilities change \ours{}-LR's gain by at most $0.1$ points (Table~\ref{tab:transforms}), so the drift costs little in $\tau$. A per-depth refit does not remove it: Platt maps $\sigma(a_dz+b_d)$ of \ours{}-LR's logit $z$, fitted at each depth on the completely expanded candidate paths of the label replays (edges whose parent path matched), stay close to the identity ($a_d$ \depthCalA{}, $b_d$ \depthCalB{} over the five targets), leave the depth-\pathDepth{} ratio at \pathDepthCalHighDeep{}, and change the gain by at most \depthCalDeltaMax{} points. On its training distribution \ours{}-LR is calibrated at every depth; on Spec-Bench its edges given a matched parent are slightly optimistic at every depth (\pathLRedge{} over all paths), and the shift compounds along paths. Goose's static rates (Appendix~\ref{app:goose}), which do not depend on depth, increasingly understate deeper paths (\pathGooseStaticHigh{} at depths $1$ to \pathGooseStaticTop{}; no depth-\pathDepth{} path reaches $0.05$).}

\begin{table}[h]
\centering
\small
\caption{\hladd{Path-level calibration on common prefixes (Qwen2.5-7B, Spec-Bench): observed rate of whole-path matches divided by the mean predicted path probability $\hat P$, by depth $d$, over all enumerated paths and over those with $\hat P\ge0.05$ (--: no such path). Depth Platt: \ours{}-LR recalibrated per depth on the label replays; Goose: Appendix~\ref{app:goose}.}}
\label{tab:paths}
\begin{tabular}{@{}lcccccccc@{}}
\toprule
 & \multicolumn{4}{c}{all paths} & \multicolumn{4}{c}{paths with $\hat P\ge0.05$} \\
\cmidrule(lr){2-5}\cmidrule(l){6-9}
Scorer & $d{=}1$ & $d{=}2$ & $d{=}3$ & $d{=}4$ & $d{=}1$ & $d{=}2$ & $d{=}3$ & $d{=}4$ \\
\midrule
\ours{}-LR & 0.97 & 0.94 & 0.92 & 0.86 & 0.97 & 0.91 & 0.84 & 0.77 \\
\ours{}-LR, depth Platt & 0.97 & 0.94 & 0.90 & 0.84 & 0.96 & 0.90 & 0.82 & 0.76 \\
\ours{}-GB & 0.97 & 0.95 & 0.94 & 0.92 & 0.99 & 0.98 & 0.97 & 0.95 \\
Iso & 0.80 & 0.61 & 0.54 & 0.48 & 0.90 & 0.92 & 0.97 & 0.99 \\
Goose static & 0.80 & 1.04 & 1.90 & 3.74 & 0.87 & 1.34 & 2.73 & -- \\
Goose inst. & 0.58 & 1.24 & 2.12 & 3.12 & 0.62 & 1.05 & 1.36 & 2.00 \\
SSSD (native) & 0.49 & 0.29 & 0.19 & 0.14 & 0.62 & 0.47 & 0.38 & 0.32 \\
\bottomrule
\end{tabular}

\end{table}

\begin{table}[h]
\centering
\small
\caption{Calibration on Spec-Bench of compared edges ($D=16$): expected calibration error, and mean predicted / observed acceptance in each depth group $d$.}
\label{tab:calibration}
\begin{tabular}{@{}llrcccc@{}}
\toprule
Target & Score & ECE & $d{=}1$ & $d{=}2$ & $d{=}3$ & $d{\ge}4$ \\
\midrule
Qwen2.5-7B & Frequency product & 0.175 & 0.28/0.14 & 0.55/0.30 & 0.71/0.42 & 0.89/0.64 \\
 & Iso (source$\times$depth) & 0.024 & 0.13/0.11 & 0.26/0.22 & 0.47/0.40 & 0.69/0.65 \\
 & \ours{}-LR & 0.005 & 0.11/0.11 & 0.24/0.23 & 0.42/0.42 & 0.66/0.64 \\
 & \ours{}-GB & 0.003 & 0.12/0.11 & 0.25/0.24 & 0.42/0.42 & 0.66/0.66 \\
\midrule
Llama-3.1-8B & Frequency product & 0.178 & 0.29/0.14 & 0.58/0.32 & 0.78/0.51 & 0.92/0.72 \\
 & Iso (source$\times$depth) & 0.026 & 0.13/0.11 & 0.28/0.25 & 0.54/0.50 & 0.74/0.75 \\
 & \ours{}-LR & 0.006 & 0.11/0.11 & 0.24/0.25 & 0.47/0.49 & 0.72/0.72 \\
 & \ours{}-GB & 0.004 & 0.12/0.12 & 0.27/0.27 & 0.50/0.50 & 0.72/0.73 \\
\midrule
Qwen3-8B & Frequency product & 0.171 & 0.27/0.13 & 0.55/0.30 & 0.69/0.40 & 0.88/0.63 \\
 & Iso (source$\times$depth) & 0.025 & 0.12/0.10 & 0.26/0.22 & 0.44/0.36 & 0.71/0.67 \\
 & \ours{}-LR & 0.006 & 0.11/0.11 & 0.23/0.23 & 0.39/0.40 & 0.65/0.64 \\
 & \ours{}-GB & 0.003 & 0.11/0.11 & 0.24/0.24 & 0.40/0.40 & 0.65/0.65 \\
\midrule
Qwen3-32B & Frequency product & 0.171 & 0.26/0.12 & 0.55/0.29 & 0.68/0.38 & 0.86/0.57 \\
 & Iso (source$\times$depth) & 0.024 & 0.11/0.10 & 0.25/0.21 & 0.41/0.33 & 0.67/0.63 \\
 & \ours{}-LR & 0.005 & 0.10/0.10 & 0.22/0.22 & 0.37/0.38 & 0.59/0.57 \\
 & \ours{}-GB & 0.003 & 0.10/0.10 & 0.23/0.23 & 0.38/0.37 & 0.60/0.59 \\
\midrule
Qwen2.5-1.5B & Frequency product & 0.168 & 0.33/0.18 & 0.62/0.38 & 0.81/0.57 & 0.92/0.80 \\
 & Iso (source$\times$depth) & 0.029 & 0.16/0.14 & 0.34/0.30 & 0.60/0.55 & 0.82/0.81 \\
 & \ours{}-LR & 0.007 & 0.14/0.14 & 0.30/0.31 & 0.54/0.55 & 0.79/0.79 \\
 & \ours{}-GB & 0.003 & 0.14/0.14 & 0.33/0.33 & 0.56/0.56 & 0.80/0.80 \\
\bottomrule
\end{tabular}

\end{table}

\begin{table}[h]
\centering
\small
\caption{All tested transforms of \ours{}-LR's probabilities (Qwen2.5-7B, Spec-Bench): gain in $\tau$ over native SSSD (\%). Table~\ref{tab:ablation} shows a subset.}
\label{tab:transforms}
\begin{tabular}{@{}lrrr@{}}
\toprule
Transform of $\hat p$ & $D{=}4$ & $D{=}8$ & $D{=}16$ \\
\midrule
calibrated $\hat p$ & $+2.9$ & $+3.8$ & $+3.3$ \\
power $\hat p^{0.5}$ or $\hat p^{2}$ & $+2.9$ & $+3.8$ & $+3.3$ \\
normalized over siblings & $+1.4$ & $-0.7$ & $+0.3$ \\
temperature $T{=}0.5$ & $+2.6$ & $+2.5$ & $+2.6$ \\
temperature $T{=}0.7$ & $+2.7$ & $+3.3$ & $+3.0$ \\
temperature $T{=}1.4$ & $+2.7$ & $+3.9$ & $+3.3$ \\
temperature $T{=}2$ & $+2.1$ & $+2.8$ & $+2.7$ \\
depth exponent $0.8^{d-1}$ & $+2.8$ & $+3.1$ & $+2.7$ \\
depth exponent $0.9^{d-1}$ & $+2.8$ & $+3.6$ & $+3.1$ \\
depth exponent $1.1^{d-1}$ & $+2.9$ & $+3.9$ & $+3.4$ \\
depth exponent $1.25^{d-1}$ & $+2.8$ & $+3.8$ & $+3.2$ \\
\bottomrule
\end{tabular}

\end{table}

\section{\texorpdfstring{\hladd{Goose's allocators on SSSD's candidates}}{Goose's allocators on SSSD's candidates}}
\label{app:goose}
\hladd{Goose v2 (its Appendix D.10;~\citealp{jin2026goose}) also allocates best-first by products of acceptance estimates along paths, with two variants: a static one multiplies the parent's score by the acceptance rate of the candidate's rank within its source, and an instance-based one maps a candidate's adjacency count and match length to an acceptance rate. The functional form and fitting are not given, so we build the closest version we can on SSSD's candidates: for each source and matched order ($1$ to $4$, with a pooled fallback), a weighted isotonic map from the candidate's log child count to acceptance, fitted on the same two-stage replay labels as \ours{}; a token proposed by both sources takes the larger estimate, and the allocator multiplies the estimates along paths as for \ours{}. Unlike the retrieval-only row of Table~\ref{tab:ablation}, it sees neither depth nor the frequency ratio and does not pool evidence across sources. In the replay of Section~\ref{sec:main} it changes $\tau$ by \gooseGain\% relative to SSSD (Table~\ref{tab:goose}), against \gooseLRGain\% for \ours{}-LR. On the common prefixes of Appendix~\ref{app:calibration} its path products overstate shallow paths and understate deep ones (Table~\ref{tab:paths}), so its trees are too wide. For the static variant we count, on SSSD's first-level candidates of the label replays (each fold's $256$ generations against the other fold's datastore), how often the $r$-th ranked candidate of each source is the next token, ranking a source's candidates by frequency ratio (ties by token id) and pooling ranks $r\ge8$; siblings are ranked the same way at every depth, a token proposed by both sources takes the larger rate, and the rates do not depend on depth. It changes $\tau$ by \gooseStaticGain\% (Table~\ref{tab:goose}), below \ours{}-LR in \gooseStaticBelowLR{} of \gooseCells{} settings, and its products understate deep paths (Table~\ref{tab:paths}). These compare one reading of each variant on fixed candidates, not Goose's full system, whose candidates and default allocator differ.}

\begin{table}[h]
\centering
\small
\caption{\hladd{Goose v2's static (rank-based) and instance-based (inst.) allocators reimplemented on SSSD's candidates and fitted on the label replays, and \ours{}-LR: gain in $\tau$ over native SSSD (\%) on Spec-Bench, per target and budget $D$.}}
\label{tab:goose}
\setlength{\tabcolsep}{3.6pt}
\begin{tabular}{@{}lcccccccccccc@{}}
\toprule
 & \multicolumn{3}{c}{$D{=}4$} & \multicolumn{3}{c}{$D{=}8$} & \multicolumn{3}{c}{$D{=}16$} & \multicolumn{3}{c}{$D{=}32$} \\
\cmidrule(lr){2-4}\cmidrule(lr){5-7}\cmidrule(lr){8-10}\cmidrule(lr){11-13}
Target & static & inst. & LR & static & inst. & LR & static & inst. & LR & static & inst. & LR \\
\midrule
Qwen2.5-1.5B & $-3.2$ & $-2.2$ & $+4.3$ & $-1.5$ & $-2.0$ & $+6.5$ & $+1.1$ & $+0.6$ & $+5.0$ & $+1.1$ & $+0.6$ & $+3.4$ \\
Qwen2.5-7B & $-2.1$ & $-1.7$ & $+2.9$ & $-1.2$ & $-0.3$ & $+3.8$ & $-0.5$ & $+0.2$ & $+3.3$ & $+0.2$ & $+0.3$ & $+2.6$ \\
Llama-3.1-8B & $-1.9$ & $-1.8$ & $+2.9$ & $-1.4$ & $-0.7$ & $+4.1$ & $0.0$ & $+0.1$ & $+3.4$ & $+0.5$ & $+0.3$ & $+2.6$ \\
Qwen3-8B & $-1.7$ & $-1.7$ & $+3.0$ & $-1.3$ & $-0.5$ & $+3.8$ & $-0.5$ & $0.0$ & $+3.5$ & $+0.2$ & $+0.3$ & $+2.9$ \\
Qwen3-32B & $-1.3$ & $-1.5$ & $+2.8$ & $-0.6$ & $-0.2$ & $+3.8$ & $-0.4$ & $-0.2$ & $+3.2$ & $+0.1$ & $+0.1$ & $+2.7$ \\
\bottomrule
\end{tabular}

\end{table}

\section{Serving code editing and output agreement}
\label{app:engine-code}
\hladd{\textbf{Configuration.} All runs use SGLang's offline engine (commit 194f2d7, with SSSD's C++ speculator and our patches from the supplementary material; Tables~\ref{tab:engine}, \ref{tab:engine-code}, \ref{tab:budget}, and~\ref{tab:adaptive} use a build that adds the discount mode and moves per-parent work out of the per-edge loop, whose native and \ours{} trees are bit-identical to the original build's) on one A100-80GB, with FP16 weights, an FP32 output head, FlashInfer attention, CUDA graphs, the radix cache disabled, and at most as many running requests as the batch size; SSSD's adaptive draft size is disabled (except in Appendix~\ref{app:engine-budget}), so each batch size uses the draft size in Table~\ref{tab:engine}. Before timing, each server generates two $8$-token requests and, for batch sizes above $1$, one batch of $32$-token requests from ShareGPT prompts disjoint from the evaluation. At batch size $1$ we sum the wall-clock times of the individual requests; at larger batch sizes we time one call that submits all requests, from submission to the last completion. Both include prefill but exclude datastore construction and fitting; throughput is generated tokens per second, and the engine's $\tau$ is generated tokens per verification step.}

\textbf{Output agreement.} On Spec-Bench, \engMatch\% (Qwen2.5-7B) and \engLMatch\% (Llama-3.1-8B) of speculative outputs match autoregressive decoding token for token over the entire sequence. A different verification tree can change the order of floating-point operations. When the leading logits are close, rounding can change which token wins, after which the two runs condition on different prefixes. At the first disagreement, the top two logits differ by at most \engTieGap{} nats wherever we have stored logits. The small gaps are consistent with numerical sensitivity. We assess output quality separately below. The latency comparison restricted to requests where all methods match in all runs covers \engCommonN{} and \engLCommonN{} of the \engCommonTotal{} latency turns; equal-output speedups are established only on these subsets, not on the full workloads or at larger batch sizes.

\hladd{\textbf{Output quality on the full workloads.} Divergence also occurs with a fixed rescaling of SSSD's priorities. At batch size $8$, tuned discounts match SSSD token for token on \qualAgreeDisc\% of requests, close to \ours{}-LR (\qualAgreeEight\%). We score every run on the Spec-Bench categories with references (Table~\ref{tab:quality}; GSM8K exact match on the last number, RAG answer-alias hit, corpus BLEU-4 for translation, ROUGE-L F1 for summarization). For CanItEdit we tested the first code block of each Qwen2.5-7B output against the benchmark's hidden tests in an isolated sandbox. These outputs come from separate runs of the original engine build. AR, SSSD, and \ours{}-LR pass \cePassEight\% of the \ceNEight{} requests at batch size $8$ and \cePassOne\% of the \ceNOne{} at batch size $1$ in every run, and on the requests where a method's output differs from AR's it passes exactly as often as AR.}

\begin{table}[h]
\centering
\small
\caption{\hladd{Full-workload output quality at batch size $8$ (Spec-Bench, the three runs of Table~\ref{tab:engine}; ranges over runs): token-for-token agreement with SSSD in paired runs and of each method with its own second run (\%), and task metrics on the categories with references ($80$ requests each).}}
\label{tab:quality}
\begin{tabular}{@{}llcccccc@{}}
\toprule
Target & Method & ${=}$SSSD & self & GSM8K & RAG & BLEU & ROUGE-L \\
\midrule
Qwen2.5-7B & AR &  & 100.0 & 77.50 & 61.25 & 30.79 & 20.05 \\
 & SSSD &  & 100.0 & 77.50 & 61.25 & 30.79 & 20.09 \\
 & Tuned disc. & 87.9 & 100.0 & 77.50 & 61.25 & 30.65 & 20.04 \\
 & \ours{}-LR & 87.1 & 100.0 & 77.50 & 61.25 & 30.65 & 20.01 \\
\midrule
Llama-3.1-8B & AR &  & 100.0 & 77.50 & 65.00 & 16.56 & 19.15 \\
 & SSSD &  & 95.2 & 77.50 & 65.00 & 16.56 & 19.17--19.23 \\
 & Tuned disc. & 92.7--93.2 & 95.0 & 78.75 & 65.00 & 16.56--16.60 & 19.11 \\
 & \ours{}-LR & 91.2--91.6 & 100.0 & 77.50 & 65.00 & 16.56 & 19.16 \\
\bottomrule
\end{tabular}

\end{table}

\textbf{Code editing.} We serve CanItEdit with Qwen2.5-7B in the configuration of Section~\ref{sec:engine}, at batch size $1$ ($D{=}32$; latency on every third request, $70$ requests) and $8$ ($D{=}16$; throughput with all $210$ requests submitted at once), three runs each in alternating method order (Table~\ref{tab:engine-code}). SSSD itself runs \engCSSSDbsOne$\times$ as fast as autoregressive decoding at batch size $1$ and \engCSSSDbsMax$\times$ at $8$, and \ours{}-LR raises its throughput by \engCLRvsSSSD\%; every run of \ours{}-LR is faster than every run of SSSD, by at least \engCLRMargin\%. For every configuration with a matching replay (all but \ours{}-GB at $D=32$), the engine's $\tau$ is within \engCTauAgree\% of the replay's on the same requests, and \engCMatch\% of outputs match autoregressive decoding; on the \engCCommonN{} of \engCCommonTotal{} latency requests where all methods match in all runs, \ours{}-LR is \engCCommonLR\% faster than SSSD \hladd{and \engCCommonLRvsDisc\% faster than tuned discounts}. At batch size $1$, scoring changes a step of \engCStepMs~ms by \engCStepLR\% for \ours{}-LR and \engCStepGB\% for \ours{}-GB, which again offsets GB's higher $\tau$.

\begin{table}[h]
\centering
\small
\caption{CanItEdit served by SGLang on one A100-80GB (Qwen2.5-7B): throughput of autoregressive decoding (AR), speedup over AR ($\times$AR) and change over SSSD ($\Delta$\%, largest in bold) of the median throughput over three runs, and tokens per verification pass $\tau$ counted by the engine.}
\label{tab:engine-code}
\begin{tabular}{@{}lrccccccccc@{}}
\toprule
 & AR & \multicolumn{2}{c}{SSSD} & \multicolumn{2}{c}{Tuned disc.} & Iso & \multicolumn{3}{c}{\ours{}-LR} & \ours{}-GB \\
\cmidrule(lr){3-4}\cmidrule(lr){5-6}\cmidrule(lr){7-7}\cmidrule(lr){8-10}\cmidrule(l){11-11}
Batch ($D$) & tok/s & $\times$AR & $\tau$ & $\Delta$\% & $\tau$ & $\Delta$\% & $\times$AR & $\Delta$\% & $\tau$ & $\Delta$\% \\
\midrule
1 (32) & 74 & 2.47 & 3.38 & $+2.2$ & 3.43 & $+0.3$ & 2.56 & $\boldsymbol{+3.7}$ & 3.50 & $0.0$ \\
8 (16) & 516 & 1.63 & 3.24 & $+1.3$ & 3.29 & $-0.5$ & 1.70 & $\boldsymbol{+4.5}$ & 3.43 & $+2.3$ \\
\bottomrule
\end{tabular}

\end{table}

\section{\texorpdfstring{\hladd{Tree size at fixed concurrency, adaptive draft size, and overhead}}{Tree size at fixed concurrency, adaptive draft size, and overhead}}
\label{app:engine-budget}
\hladd{With the batch size fixed, we vary the tree budget for Qwen2.5-7B on Spec-Bench (Table~\ref{tab:budget}), and we enable SSSD's adaptive draft size, which picks each step's budget from the measured acceptance (Table~\ref{tab:adaptive}); the tuned discounts then use the factors refined for the largest budget not above the current one. Every configuration runs three times in alternating order, as in Section~\ref{sec:engine}. \ours{}-LR's gain over SSSD is \engRBudgetLRvsSSSD\% across budgets and \engRAdaptLRvsSSSD\% with adaptive draft sizes, and its gain over tuned discounts \engRBudgetLRvsDisc\% and \engRAdaptLRvsDisc\%. The fastest budget for \ours{}-LR is $D=\engRBudgetBestOne$ at batch size $1$ and $D=\engRBudgetBestEight$ at $8$. The budget matters more than the scores at batch size $8$: SSSD's default $D=16$ runs at \engRBudgetSSSDvsARdefEight$\times$ AR, whereas $D=\engRBudgetSSSDBestEightD$ runs at \engRBudgetSSSDvsARbestEight$\times$, and \ours{}-LR at that budget at \engRBudgetLRvsARbestEight$\times$. At this load a smaller budget turns SSSD's slowdown into a speedup, and \ours{}'s gain adds to it. Appendix~\ref{app:engine-budget-more} repeats these runs for Llama-3.1-8B and sweeps smaller budgets at batch sizes $16$ and $32$.}

\begin{table}[h]
\centering
\small
\caption{\hladd{Tree budget at fixed concurrency (Qwen2.5-7B, Spec-Bench, median of three runs): SSSD's speedup over AR and $\tau$, change in throughput over SSSD of tuned discounts and \ours{}-LR, and \ours{}-LR over tuned discounts. $^\ast$: SSSD's default budget for the batch size.}}
\label{tab:budget}
\begin{tabular}{@{}llcccccc@{}}
\toprule
Batch & $D$ & SSSD $\times$AR & SSSD $\tau$ & Disc.\ $\Delta$\% & LR $\Delta$\% & LR $\tau$ & LR vs.\ disc.\ \% \\
\midrule
1 & 4 & 1.32 & 1.60 & $+1.0$ & $+2.6$ & 1.66 & $+1.6$ \\
 & 8 & 1.38 & 1.78 & $+1.6$ & $+2.3$ & 1.84 & $+0.6$ \\
 & 16 & 1.44 & 1.90 & $+1.3$ & $+3.0$ & 1.97 & $+1.7$ \\
 & 32$^\ast$ & 1.46 & 1.98 & $+0.5$ & $+1.0$ & 2.02 & $+0.5$ \\
\midrule
8 & 4 & 1.22 & 1.61 & $+0.4$ & $+1.5$ & 1.66 & $+1.1$ \\
 & 8 & 1.19 & 1.79 & $+2.0$ & $+2.2$ & 1.86 & $+0.2$ \\
 & 16$^\ast$ & 0.99 & 1.93 & $+1.4$ & $+2.2$ & 1.99 & $+0.8$ \\
 & 32 & 0.72 & 1.99 & $+0.5$ & $+1.2$ & 2.04 & $+0.8$ \\
\bottomrule
\end{tabular}

\end{table}

\begin{table}[h]
\centering
\small
\caption{\hladd{SSSD's adaptive draft size (Qwen2.5-7B, Spec-Bench, median of three runs) against the fixed budgets of Table~\ref{tab:engine}: SSSD's speedup over AR, and the change in throughput of \ours{}-LR over SSSD and over tuned discounts.}}
\label{tab:adaptive}
\begin{tabular}{@{}lcccccc@{}}
\toprule
 & \multicolumn{2}{c}{SSSD $\times$AR} & \multicolumn{2}{c}{LR $\Delta$\% vs.\ SSSD} & \multicolumn{2}{c}{LR vs.\ disc.\ \%} \\
\cmidrule(lr){2-3}\cmidrule(lr){4-5}\cmidrule(l){6-7}
Batch ($D$) & fixed & adaptive & fixed & adaptive & fixed & adaptive \\
\midrule
1 (32) & 1.46 & 1.46 & $+1.0$ & $+1.1$ & $+0.5$ & $+0.7$ \\
8 (16) & 0.99 & 0.99 & $+2.2$ & $+2.1$ & $+0.8$ & $+0.8$ \\
16 (8) & 0.93 & 0.95 & $+3.1$ & $+1.3$ & $+1.3$ & $+0.3$ \\
32 (4) & 0.83 & 0.82 & $+1.2$ & $+1.0$ & $+0.1$ & $+0.2$ \\
\bottomrule
\end{tabular}

\end{table}

\hladd{\textbf{Where the overhead goes.} Throughput relative to SSSD is the ratio of the engine's $\tau$ divided by the ratio of the time per verification step. Table~\ref{tab:overhead} splits the gains at SSSD's default budgets this way. On Spec-Bench, \ours{}-LR raises the engine's $\tau$ by \ovLRtau\% and its steps are \ovLRstep\% longer (median \ovLRstepMed{} points against a median $\tau$ gain of \ovLRtauMed{}), leaving \ovLRtput\% in throughput. The tuned discounts, which build trees at native cost, raise $\tau$ by \ovDiscTau\% and change the step by \ovDiscStep\%, so the longer steps come from \ours{}'s CPU work (tree building and the per-request state) rather than from verifying different trees.}

\begin{table}[h]
\centering
\small
\caption{\hladd{Engine gains over SSSD at SSSD's default budgets split into tokens per verification step ($\tau$, pooled over the three runs of Tables~\ref{tab:engine} and~\ref{tab:engine-code}) and time per step, derived as the ratio of the change in $\tau$ to the change in median throughput (tok/s); changes in \%.}}
\label{tab:overhead}
\begin{tabular}{@{}llcccccc@{}}
\toprule
 & & \multicolumn{3}{c}{Tuned discounts} & \multicolumn{3}{c}{\ours{}-LR} \\
\cmidrule(lr){3-5}\cmidrule(l){6-8}
Workload, target & Batch ($D$) & $\tau$ & step & tok/s & $\tau$ & step & tok/s \\
\midrule
Spec-Bench, Qwen2.5-7B & 1 ($32$) & $+0.6$ & $0.0$ & $+0.5$ & $+2.3$ & $+1.3$ & $+1.0$ \\
 & 8 ($16$) & $+1.1$ & $-0.3$ & $+1.4$ & $+3.0$ & $+0.8$ & $+2.2$ \\
 & 16 ($8$) & $+1.7$ & $-0.1$ & $+1.8$ & $+3.6$ & $+0.5$ & $+3.1$ \\
 & 32 ($4$) & $+0.8$ & $-0.4$ & $+1.1$ & $+2.8$ & $+1.6$ & $+1.2$ \\
\midrule
Spec-Bench, Llama-3.1-8B & 1 ($32$) & $+0.9$ & $+0.4$ & $+0.5$ & $+3.6$ & $+1.6$ & $+1.9$ \\
 & 8 ($16$) & $+1.9$ & $+0.2$ & $+1.7$ & $+2.8$ & $+0.9$ & $+1.9$ \\
 & 16 ($8$) & $+1.7$ & $+0.7$ & $+1.0$ & $+3.4$ & $+1.3$ & $+2.0$ \\
 & 32 ($4$) & $+1.2$ & $+0.4$ & $+0.8$ & $+3.1$ & $+2.6$ & $+0.5$ \\
\midrule
CanItEdit, Qwen2.5-7B & 1 ($32$) & $+1.7$ & $-0.5$ & $+2.2$ & $+3.6$ & $-0.1$ & $+3.7$ \\
 & 8 ($16$) & $+1.6$ & $+0.3$ & $+1.3$ & $+5.9$ & $+1.4$ & $+4.5$ \\
\bottomrule
\end{tabular}

\end{table}

\section{Composing retrieval sources}
\label{app:compose}
\begin{table}[h]
\centering
\small
\caption{\textbf{Refitted on each enlarged pool, \ours{}-LR gains from every added source; fixed extensions of native and frequency scores mostly lose.} Qwen2.5-7B on Spec-Bench: gain in $\tau$ (\%, $D=8$ / $D=16$) over native SSSD on its own candidates when prompt lookup (PLD) and token recycling (TR; warm: initialized from the datastore generations) add candidates. Iso, LR, and GB are refitted on each pool; native and frequency scores use fixed extensions to the new sources, which are our controls rather than SSSD configurations (bold: best non-oracle per pool and budget).}
\label{tab:compose}
\begin{tabular}{@{}lcccc@{}}
\toprule
Score & SSSD & +PLD & +PLD+TR & +TR (warm) \\
\midrule
Native (SSSD) & 0.0 / 0.0 & $-4.3$ / $+0.3$ & $-6.0$ / $-7.2$ & $-15.1$ / $-14.5$ \\
Frequency product & $-2.9$ / $-2.1$ & $-4.6$ / $-2.8$ & $-6.1$ / $-7.4$ & $-11.6$ / $-13.7$ \\
Iso (source$\times$depth) & $+0.8$ / $+1.1$ & $+0.5$ / $+1.2$ & $-0.8$ / $-0.3$ & $-3.7$ / $-3.5$ \\
\ours{}-LR & $+3.8$ / $+3.3$ & $+3.9$ / $+3.7$ & $+4.1$ / $+4.6$ & $+4.1$ / $+4.7$ \\
\ours{}-GB & $\boldsymbol{+5.0}$ / $\boldsymbol{+4.4}$ & $\boldsymbol{+4.9}$ / $\boldsymbol{+4.6}$ & $\boldsymbol{+6.2}$ / $\boldsymbol{+6.9}$ & $\boldsymbol{+6.3}$ / $\boldsymbol{+7.2}$ \\
Oracle & $+27.5$ / $+19.3$ & $+27.6$ / $+19.7$ & $+42.8$ / $+35.7$ & $+48.2$ / $+40.8$ \\
\bottomrule
\end{tabular}

\end{table}

Corollary~\ref{cor:fusion} characterizes the source-wise scores that are optimal on every candidate tree. Table~\ref{tab:compose} adds prompt lookup~\citep{saxena2023pld} and token recycling~\citep{luo2025tokenrecycling} to SSSD's candidates (Appendix~\ref{app:replay} specifies both). The enlarged pools raise the oracle's gain from \compOracleOwn\% to as much as \compOracleTrh\%, yet with native or frequency scores the same budget yields up to \compWorstNative\% \emph{fewer} tokens per pass than native SSSD on its own candidates. We extend these scores to the new sources by their natural analogues, a frequency ratio of $1$ for a prompt-lookup continuation and the target's probability for a recycled candidate, a scale unrelated to frequency ratios; these extensions are controls, not configurations of SSSD. Per-source isotonic calibration limits the damage but still falls up to \compWorstIso\% below native SSSD. In contrast, \ours{}-LR, refitted on each pool, gains from every added source, reaching \compLRBest\%, and \ours{}-GB rises from \gbOwnEight\% to \gbAllEight\% at $D=8$ with prompt lookup and recycling. The same holds on Llama-3.1-8B, whose tokenizer differs: with prompt lookup and recycling added, native and frequency scores lose \llamaCompLoss\% at $D\in\{8,16\}$, whereas \ours{}-LR rises from \llamaCompLROwn\% to \llamaCompLR\% and \ours{}-GB reaches \llamaCompGB\%. These results cover the tested pools, not arbitrary sources, and are replay measurements: end-to-end gains and the cost of exposing recycled distributions are not evaluated here.

\section{\texorpdfstring{\hladd{A cheaper learned scorer}}{A cheaper learned scorer}}
\label{app:gb30}
\hladd{\textbf{Selection.} \ours{}-GB is more accurate than \ours{}-LR in replay but takes several times as long to build a tree (Section~\ref{sec:engine}). To test whether that cost can be cut without giving up the estimates, we fixed a protocol before running any test set. The candidates were piecewise-linear additive versions of \ours{}-LR, with and without depth interactions, and \ours{}-GB with $30$ trees instead of $300$ (same features, labels, and other hyperparameters). The one with the lowest cross-fold held-out log-loss on the replay labels of tree edges was to be checked by exact replay of $256$ held-out ShareGPT generations of Qwen2.5-7B (not used for labels), against the other fold's datastore, where it had to keep at least half of \ours{}-GB's advantage over \ours{}-LR at $D\in\{8,16\}$, and then run once on every target, budget, and workload. The $30$-tree model, \ours{}-GB30, was selected and passed the replay check.}

\hladd{\textbf{Results.} On Spec-Bench, \ours{}-GB30 raises $\tau$ over native SSSD by \gbThirtyGain\% (Table~\ref{tab:gb30}), above \ours{}-LR in \gbThirtyAboveLR{} of \gbThirtyCells{} settings by \gbThirtyOverLR{} points, with $95\%$ question-level bootstrap intervals that exclude zero in \gbThirtySigLR{}. On HumanEval and CanItEdit it is above \ours{}-LR in \gbThirtyCodeAbove{} of \gbThirtyCodeCells{} settings and below it, with intervals that exclude zero, in \gbThirtyCodeSigNeg{} (the two Qwen3 targets on CanItEdit at $D=8$, where \ours{}-GB is also close to \ours{}-LR). Across the three workloads it keeps a median \gbThirtyShare\% of \ours{}-GB's advantage over \ours{}-LR. On one core and in one session, it builds a tree in \buildGBThirtyR~$\mu$s at $D=4$--$32$, \buildGBThirtyOverLR\% more than \ours{}-LR and \buildGBThirtyUnderGB\% less than \ours{}-GB. Its throughput in SGLang is reported in the next paragraph.}

\hladd{\textbf{Faster tree evaluation.} These build times, like those of Section~\ref{sec:engine}, evaluate every tree node by node for each candidate edge. Two changes cut this cost without changing any score. \ours{}-GB evaluates its trees with QuickScorer~\citep{lucchese2015quickscorer}, which visits, feature by feature, only the nodes whose test fails and clears their left subtrees from a per-tree bit mask of reachable leaves; five of the $28$ features (Appendix~\ref{app:features}) are the same for all children of a parent, so their masks are applied once per parent. \ours{}-GB30 steps through eight trees at a time without branches. On all \treeEvalRowsM{}M feature rows of the label replays of Qwen2.5-7B and Llama-3.1-8B, and on rows with a feature set to each split threshold, its floating-point neighbors, NaN, or $\pm\infty$, every score is bitwise identical to node-by-node evaluation, and with \ours{}-GB the C++ builder produces identical trees in all \treeEvalRounds{} rounds of $20$ Spec-Bench turns of Qwen2.5-7B at $D\in\{8,16,32\}$. On one core and in one session, \ours{}-GB then builds a tree in \buildQsGBGroupR~$\mu$s at $D=4$--$32$, \buildQsGBSaving\% less than before and \buildQsGBOverLR{} times \ours{}-LR's \buildQsLRR~$\mu$s (\buildQsGBOldOverLR{} times before), and \ours{}-GB30 in \buildQsGBThirtyR~$\mu$s, \buildQsGBThirtyOverLR\% more than \ours{}-LR (\buildQsGBThirtyOldOverLR\% before). With these evaluators we served both in SGLang and reran every method of Table~\ref{tab:engine} and Table~\ref{tab:engine-code} alongside them, each setting on one A100-80GB of the same machine (Table~\ref{tab:engine-treeeval}). Relative to \ours{}-LR, \ours{}-GB30 changes the median throughput by \engTGBThirtyvsLR\%, ahead in \engTGBThirtyAheadLR{} of the \engTConfigs{} settings, and \ours{}-GB by \engTGBvsLR\%, although \ours{}-GB30 raises the engine's $\tau$ over \ours{}-LR by \engTGBThirtyTauvsLR\% in every setting. Both \ours{}-GB30 and \ours{}-LR stay ahead of tuned discounts in all \engTConfigs{} settings of this rerun, by \engTGBThirtyvsDisc\% and \engTLRvsDisc\%. Faster evaluation thus brings the learned trees level with \ours{}-LR but not past it, and the throughput in Section~\ref{sec:engine} keeps \ours{}-LR and node-by-node evaluation.}

\begin{table}[h]
\centering
\small
\caption{\hladd{\ours{}-GB30 ($30$ trees) against \ours{}-LR and \ours{}-GB ($300$ trees): gain in $\tau$ over native SSSD (\%) on Spec-Bench with retrieval fixed, per target and budget $D$. \ours{}-GB30 was selected on held-out ShareGPT replays before any test set was run.}}
\label{tab:gb30}
\setlength{\tabcolsep}{3.6pt}
\begin{tabular}{@{}lcccccccccccc@{}}
\toprule
 & \multicolumn{3}{c}{$D{=}4$} & \multicolumn{3}{c}{$D{=}8$} & \multicolumn{3}{c}{$D{=}16$} & \multicolumn{3}{c}{$D{=}32$} \\
\cmidrule(lr){2-4}\cmidrule(lr){5-7}\cmidrule(lr){8-10}\cmidrule(lr){11-13}
Target & LR & GB30 & GB & LR & GB30 & GB & LR & GB30 & GB & LR & GB30 & GB \\
\midrule
Qwen2.5-1.5B & $+4.3$ & $+4.7$ & $+5.0$ & $+6.5$ & $+7.1$ & $+7.2$ & $+5.0$ & $+5.7$ & $+5.9$ & $+3.4$ & $+3.8$ & $+4.1$ \\
Qwen2.5-7B & $+2.9$ & $+3.4$ & $+3.8$ & $+3.8$ & $+4.7$ & $+5.0$ & $+3.3$ & $+4.1$ & $+4.4$ & $+2.6$ & $+3.2$ & $+3.4$ \\
Llama-3.1-8B & $+2.9$ & $+3.6$ & $+3.9$ & $+4.1$ & $+4.9$ & $+5.3$ & $+3.4$ & $+4.2$ & $+4.7$ & $+2.6$ & $+3.0$ & $+3.4$ \\
Qwen3-8B & $+3.0$ & $+3.1$ & $+3.5$ & $+3.8$ & $+4.3$ & $+4.6$ & $+3.5$ & $+4.0$ & $+4.2$ & $+2.9$ & $+3.3$ & $+3.3$ \\
Qwen3-32B & $+2.8$ & $+3.1$ & $+3.5$ & $+3.8$ & $+4.3$ & $+4.7$ & $+3.2$ & $+3.7$ & $+4.0$ & $+2.7$ & $+3.1$ & $+3.2$ \\
\bottomrule
\end{tabular}

\end{table}

\begin{table}[h]
\centering
\small
\setlength{\tabcolsep}{4pt}
\caption{\hladd{SGLang throughput with the faster tree evaluation of Appendix~\ref{app:gb30}, all methods rerun together (settings of Tables~\ref{tab:engine} and~\ref{tab:engine-code}): median of three runs over AR, and of \ours{}-GB ($300$ trees) and \ours{}-GB30 over \ours{}-LR (\%). Underlined: all three runs slower than all three runs of \ours{}-LR; bold: all three faster.}}
\label{tab:engine-treeeval}
\begin{tabular}{@{}lllccccccc@{}}
\toprule
 & & & \multicolumn{5}{c}{Throughput ($\times$AR)} & \multicolumn{2}{c}{vs.\ \ours{}-LR (\%)} \\
\cmidrule(lr){4-8}\cmidrule(l){9-10}
Workload & Target & Batch ($D$) & SSSD & Tuned disc. & LR & GB & GB-30 & GB & GB-30 \\
\midrule
Spec-Bench & Qwen2.5-7B & 1 (32) & 1.46 & 1.47 & 1.48 & 1.46 & 1.49 & $-0.9$ & $+1.2$ \\
 &  & 8 (16) & 0.99 & 1.00 & 1.01 & 1.01 & 1.01 & $-0.6$ & $+0.2$ \\
 &  & 16 (8) & 0.94 & 0.95 & 0.96 & 0.95 & 0.96 & \underline{$-1.3$} & $0.0$ \\
 &  & 32 (4) & 0.84 & 0.84 & 0.85 & 0.84 & 0.84 & \underline{$-0.8$} & $-0.6$ \\
\midrule
Spec-Bench & Llama-3.1-8B & 1 (32) & 1.44 & 1.45 & 1.48 & 1.44 & 1.49 & \underline{$-2.3$} & $+0.7$ \\
 &  & 8 (16) & 1.07 & 1.08 & 1.08 & 1.08 & 1.09 & $-0.3$ & $+0.7$ \\
 &  & 16 (8) & 0.97 & 0.98 & 0.99 & 0.98 & 0.99 & $-1.1$ & $0.0$ \\
 &  & 32 (4) & 0.89 & 0.89 & 0.89 & 0.89 & 0.89 & $-0.1$ & $-0.2$ \\
\midrule
CanItEdit & Qwen2.5-7B & 1 (32) & 2.48 & 2.52 & 2.55 & 2.52 & 2.54 & \underline{$-1.5$} & \underline{$-0.5$} \\
 &  & 8 (16) & 1.64 & 1.67 & 1.71 & 1.69 & 1.71 & $-0.8$ & $+0.4$ \\
\bottomrule
\end{tabular}

\end{table}

\section{\texorpdfstring{\hladd{Tree size and adaptive draft size on Llama-3.1-8B, and smaller budgets at high load}}{Tree size and adaptive draft size on Llama-3.1-8B, and smaller budgets at high load}}
\label{app:engine-budget-more}
\hladd{We repeat the fixed-concurrency and adaptive runs of Appendix~\ref{app:engine-budget} for Llama-3.1-8B (Tables~\ref{tab:budget-llama} and~\ref{tab:adaptive-llama}), and sweep budgets below SSSD's defaults at batch sizes $16$ and $32$ for both targets (Table~\ref{tab:small-budget}). All methods, AR included, are rerun together on one machine, three runs each in alternating order. As for Qwen2.5-7B, \ours{}-LR is faster than SSSD at every budget at batch sizes $1$ and $8$ (by \engBLlamaBudgetLRvsSSSD\%) and with adaptive draft sizes at batch sizes $1$--$32$ (by \engBLlamaAdaptLRvsSSSD\%), each of its runs faster than each run of SSSD in all \engBLlamaConfigs{} settings; relative to tuned discounts it changes throughput by \engBLlamaBudgetLRvsDisc\% and \engBLlamaAdaptLRvsDisc\%. At batch size $8$ the budget again matters more than the scores: SSSD's default $D=16$ runs at \engBLlamaBudgetSSSDvsARdefEight$\times$ AR, $D=\engBLlamaBudgetSSSDBestEightD$ at \engBLlamaBudgetSSSDvsARbestEight$\times$, and \ours{}-LR at that budget at \engBLlamaBudgetLRvsARbestEight$\times$. At batch size $16$, halving SSSD's default budget to $D=4$ turns a slowdown (\ours{}-LR at \engBSmallSixteenDefLRvsAR$\times$ AR with $D=8$) into a speedup: SSSD runs at \engBSmallSixteenFourSSSDvsAR$\times$ AR and \ours{}-LR at \engBSmallSixteenFourLRvsAR$\times$, \engBSmallSixteenFourLRvsSSSD\% above SSSD. At batch size $32$ no budget from $2$ to $4$ reaches AR (at most \engBSmallThirtyTwoMaxVsAR$\times$), so AR is preferable there on this setup. At this load and SSSD's default budget, \ours{}-LR and SSSD are level on Llama-3.1-8B: slightly ahead in Table~\ref{tab:engine} and slightly behind in this rerun. With single-token drafts ($D=2$) \ours{}-LR has almost nothing to allocate and changes throughput by \engBSmallDTwoLRvsSSSD\% relative to SSSD. The tuned discounts were refined for $D=4$--$32$ only and are not run at $D=2$ and $3$.}

\begin{table}[h]
\centering
\small
\caption{\hladd{Tree budget at fixed concurrency for Llama-3.1-8B (Spec-Bench, median of three runs), as in Table~\ref{tab:budget}. $^\ast$: SSSD's default budget for the batch size.}}
\label{tab:budget-llama}
\begin{tabular}{@{}llcccccc@{}}
\toprule
Batch & $D$ & SSSD $\times$AR & SSSD $\tau$ & Disc.\ $\Delta$\% & LR $\Delta$\% & LR $\tau$ & LR vs.\ disc.\ \% \\
\midrule
1 & 4 & 1.38 & 1.67 & $+0.8$ & $+1.2$ & 1.70 & $+0.4$ \\
 & 8 & 1.44 & 1.84 & $+1.2$ & $+3.4$ & 1.93 & $+2.3$ \\
 & 16 & 1.54 & 2.00 & $+1.7$ & $+1.0$ & 2.03 & $-0.7$ \\
 & 32$^\ast$ & 1.44 & 2.05 & $+0.8$ & $+2.8$ & 2.12 & $+2.0$ \\
\midrule
8 & 4 & 1.20 & 1.68 & $+0.7$ & $+1.2$ & 1.73 & $+0.5$ \\
 & 8 & 1.20 & 1.88 & $+1.4$ & $+2.5$ & 1.95 & $+1.1$ \\
 & 16$^\ast$ & 1.05 & 2.01 & $+1.6$ & $+1.5$ & 2.07 & $-0.2$ \\
 & 32 & 0.74 & 2.08 & $+1.7$ & $+1.9$ & 2.14 & $+0.3$ \\
\bottomrule
\end{tabular}

\end{table}

\begin{table}[h]
\centering
\small
\caption{\hladd{SSSD's adaptive draft size for Llama-3.1-8B (Spec-Bench, median of three runs), as in Table~\ref{tab:adaptive}, against fixed budgets from the same runs.}}
\label{tab:adaptive-llama}
\begin{tabular}{@{}lcccccc@{}}
\toprule
 & \multicolumn{2}{c}{SSSD $\times$AR} & \multicolumn{2}{c}{LR $\Delta$\% vs.\ SSSD} & \multicolumn{2}{c}{LR vs.\ disc.\ \%} \\
\cmidrule(lr){2-3}\cmidrule(lr){4-5}\cmidrule(l){6-7}
Batch ($D$) & fixed & adaptive & fixed & adaptive & fixed & adaptive \\
\midrule
1 (32) & 1.44 & 1.44 & $+2.8$ & $+2.8$ & $+2.0$ & $+1.9$ \\
8 (16) & 1.05 & 1.05 & $+1.5$ & $+1.8$ & $-0.2$ & $-0.2$ \\
16 (8) & 0.97 & 0.97 & $+1.7$ & $+1.5$ & $+0.4$ & $+0.4$ \\
32 (4) & 0.89 & 0.87 & $-0.5$ & $+1.1$ & $-0.2$ & $+0.2$ \\
\bottomrule
\end{tabular}

\end{table}

\begin{table}[h]
\centering
\small
\setlength{\tabcolsep}{4pt}
\caption{\hladd{Budgets at and below SSSD's default at batch sizes $16$ and $32$ (Spec-Bench, median of three runs): speedup over AR of SSSD, tuned discounts (refined for $D\geq 4$ only) and \ours{}-LR, \ours{}-LR's change in throughput over SSSD, and its $\tau$. $^\ast$: SSSD's default budget.}}
\label{tab:small-budget}
\begin{tabular}{@{}llcccccc@{}}
\toprule
Target & Batch & $D$ & SSSD $\times$AR & Disc.\ $\times$AR & LR $\times$AR & LR $\Delta$\% vs.\ SSSD & LR $\tau$ \\
\midrule
Qwen2.5-7B & 16 & 2 & 1.01 & -- & 1.01 & $-0.1$ & 1.36 \\
 &  & 3 & 1.05 & -- & 1.06 & $+0.9$ & 1.56 \\
 &  & 4 & 1.07 & 1.08 & 1.08 & $+1.4$ & 1.67 \\
 &  & 8$^\ast$ & 0.94 & 0.95 & 0.95 & $+1.2$ & 1.86 \\
\midrule
Qwen2.5-7B & 32 & 2 & 0.90 & -- & 0.89 & $-0.5$ & 1.36 \\
 &  & 3 & 0.88 & -- & 0.88 & $-0.1$ & 1.55 \\
 &  & 4$^\ast$ & 0.84 & 0.85 & 0.85 & $+0.7$ & 1.66 \\
\midrule
Llama-3.1-8B & 16 & 2 & 0.97 & -- & 0.96 & $-0.7$ & 1.40 \\
 &  & 3 & 1.04 & -- & 1.04 & $+0.3$ & 1.60 \\
 &  & 4 & 1.04 & 1.05 & 1.06 & $+1.6$ & 1.73 \\
 &  & 8$^\ast$ & 0.97 & 0.98 & 0.98 & $+1.7$ & 1.95 \\
\midrule
Llama-3.1-8B & 32 & 2 & 0.87 & -- & 0.86 & $-1.4$ & 1.40 \\
 &  & 3 & 0.88 & -- & 0.89 & $+0.6$ & 1.60 \\
 &  & 4$^\ast$ & 0.89 & 0.89 & 0.88 & $-0.5$ & 1.72 \\
\bottomrule
\end{tabular}

\end{table}

\clearpage
\section{\texorpdfstring{\hladd{Serving code editing on Llama-3.1-8B}}{Serving code editing on Llama-3.1-8B}}
\label{app:engine-code-llama}
\hladd{We repeat the CanItEdit serving runs of Table~\ref{tab:engine-code} for Llama-3.1-8B (Table~\ref{tab:engine-code-llama}) with the same configuration (Appendix~\ref{app:engine-code}): SSSD's default budgets at batch sizes $1$ and $8$, the tuned discounts fitted on chat replays, and three runs each in alternating order. \ours{}-LR raises SSSD's throughput by \engKLRvsSSSD\% and is \engKLRvsDisc\% faster than the tuned discounts, which gain \engKDiscvsSSSD\% over SSSD; at both batch sizes every run of \ours{}-LR is faster than every run of SSSD and of the tuned discounts. \ours{}-LR runs at \engKLRvsARbsOne$\times$ AR at batch size $1$ and \engKLRvsARbsEight$\times$ at $8$. On the \engKCommonN{} of \engKCommonTotal{} latency requests where all methods match autoregressive decoding in all runs, \ours{}-LR is \engKCommonLR\% faster than SSSD and \engKCommonLRvsDisc\% faster than the tuned discounts. As for Qwen2.5-7B, the learned scores' clearest serving benefit over the tuned rule is on code editing.}

\begin{table}[h]
\centering
\small
\caption{\hladd{CanItEdit served by SGLang for Llama-3.1-8B (median of three runs), as in Table~\ref{tab:engine-code}: AR throughput, SSSD's speedup over AR, change in throughput over SSSD of tuned discounts and \ours{}-LR, \ours{}-LR's $\tau$, and \ours{}-LR over tuned discounts (bold: every run faster).}}
\label{tab:engine-code-llama}
\begin{tabular}{@{}lcccccc@{}}
\toprule
Batch ($D$) & AR tok/s & SSSD $\times$AR & Disc.\ $\Delta$\% & LR $\Delta$\% & LR $\tau$ & LR vs.\ disc.\ \% \\
\midrule
1 (32) & 70.8 & 2.33 & $+1.2$ & $+2.4$ & 3.42 & $\boldsymbol{+1.2}$ \\
8 (16) & 484.4 & 1.65 & $+0.7$ & $+3.3$ & 3.31 & $\boldsymbol{+2.6}$ \\
\bottomrule
\end{tabular}

\end{table}

\section{\texorpdfstring{\hladd{Serving HumanEval}}{Serving HumanEval}}
\label{app:engine-humaneval}
\hladd{We serve HumanEval ($164$ problems, Appendix~\ref{app:humaneval}) with Qwen2.5-7B and Llama-3.1-8B in the configuration of Appendix~\ref{app:engine-code} (Table~\ref{tab:engine-humaneval}): SSSD's default budgets at batch sizes $1$ ($D{=}32$; latency on every second problem, $82$ problems) and $8$ ($D{=}16$; all problems at once), the tuned discounts fitted on chat replays, and three runs each in alternating order. \ours{}-LR raises SSSD's throughput by \engHLRvsSSSD\%, and every run of \ours{}-LR is faster than every run of SSSD in all \engHConfigs{} settings. Relative to the tuned discounts, which gain \engHDiscvsSSSD\% over SSSD, it is \engHLRvsDisc\% faster, and every run of \ours{}-LR is faster than every run of the discounts in all \engHLRDiscClear{} settings. On the batch-size-$1$ problems where all methods match autoregressive decoding in all runs (\engHQwenCommonN{} and \engHLlamaCommonN{} of \engHQwenCommonTotal{}), \ours{}-LR is \engHQwenCommonLR\% and \engHLlamaCommonLR\% faster than SSSD and \engHQwenCommonLRvsDisc\% and \engHLlamaCommonLRvsDisc\% faster than the tuned discounts. Running each output's first code block against HumanEval's tests in an isolated sandbox, AR, SSSD, the tuned discounts, and \ours{}-LR pass the same share of problems in every run for Qwen2.5-7B (\engHPassQwenOneAR\% at batch size $1$, \engHPassQwenEightAR\% at $8$) and for Llama-3.1-8B at batch size $1$ (\engHPassLlamaOneAR\%); for Llama-3.1-8B at batch size $8$, all three speculative methods, SSSD included, pass one problem fewer than AR in every run (\engHPassLlamaEightSpec\% vs.\ \engHPassLlamaEightAR\%).}

\begin{table}[h]
\centering
\small
\caption{\hladd{HumanEval served by SGLang (median of three runs), as in Table~\ref{tab:engine-code}: AR throughput, SSSD's speedup over AR, change in throughput over SSSD of tuned discounts and \ours{}-LR, \ours{}-LR's $\tau$, and \ours{}-LR over tuned discounts (bold: every run faster).}}
\label{tab:engine-humaneval}
\begin{tabular}{@{}llcccccc@{}}
\toprule
Target & Batch ($D$) & AR tok/s & SSSD $\times$AR & Disc.\ $\Delta$\% & LR $\Delta$\% & LR $\tau$ & LR vs.\ disc.\ \% \\
\midrule
Qwen2.5-7B & 1 (32) & 74.1 & 1.67 & $+0.4$ & $+1.8$ & 2.31 & $\boldsymbol{+1.4}$ \\
 & 8 (16) & 525.8 & 1.09 & $+1.4$ & $+2.5$ & 2.20 & $\boldsymbol{+1.1}$ \\
\midrule
Llama-3.1-8B & 1 (32) & 71.0 & 1.69 & $+0.1$ & $+1.5$ & 2.47 & $\boldsymbol{+1.5}$ \\
 & 8 (16) & 493.1 & 1.20 & $+1.4$ & $+2.3$ & 2.33 & $\boldsymbol{+0.9}$ \\
\bottomrule
\end{tabular}

\end{table}

\end{document}